%% file: main.tex
\documentclass[10pt,twocolumn,letterpaper]{article}

\usepackage{iftex}
\ifXeTeX
  \usepackage[T1]{fontenc}
\fi
\usepackage[pagenumbers]{cvpr}
\usepackage{cuted}
\usepackage{booktabs}
\usepackage{multirow}
\usepackage{xcolor}
\usepackage{colortbl}

\definecolor{cvprblue}{rgb}{0.21,0.49,0.74}
\usepackage{hyperref}
\hypersetup{breaklinks=true,colorlinks=true,allcolors=cvprblue}

\def\confName{CVPR}
\def\confYear{2027}

\title{EventWorld: Forecasting Future Geometry from Events Alone}

\author{%
\setlength{\tabcolsep}{0pt}%
\begin{tabular}{>{\centering\arraybackslash}p{4.3cm}@{\hspace{1em}}>{\centering\arraybackslash}p{4.3cm}@{\hspace{1em}}>{\centering\arraybackslash}p{4.3cm}}
Junhao Yan & Dachun Kai\textsuperscript{\dag} & Xiaoyan Sun\\[2pt]
\small Wuhan University\endgraf of Technology &
\small Nanyang Technological\endgraf University &
\small University of Science and\endgraf Technology of China\\[1pt]
\small\ttfamily yanjunhao@whut.edu.cn &
\small\ttfamily dachun.kai@ntu.edu.sg &
\small\ttfamily sunxiaoyan@ustc.edu.cn
\end{tabular}%
}

\begin{document}
\maketitle
{\renewcommand{\thefootnote}{\fnsymbol{footnote}}\footnotetext[2]{Corresponding author.}}
\begin{strip}
\vspace*{-32pt}
    \centering
    \includegraphics[width=\textwidth]{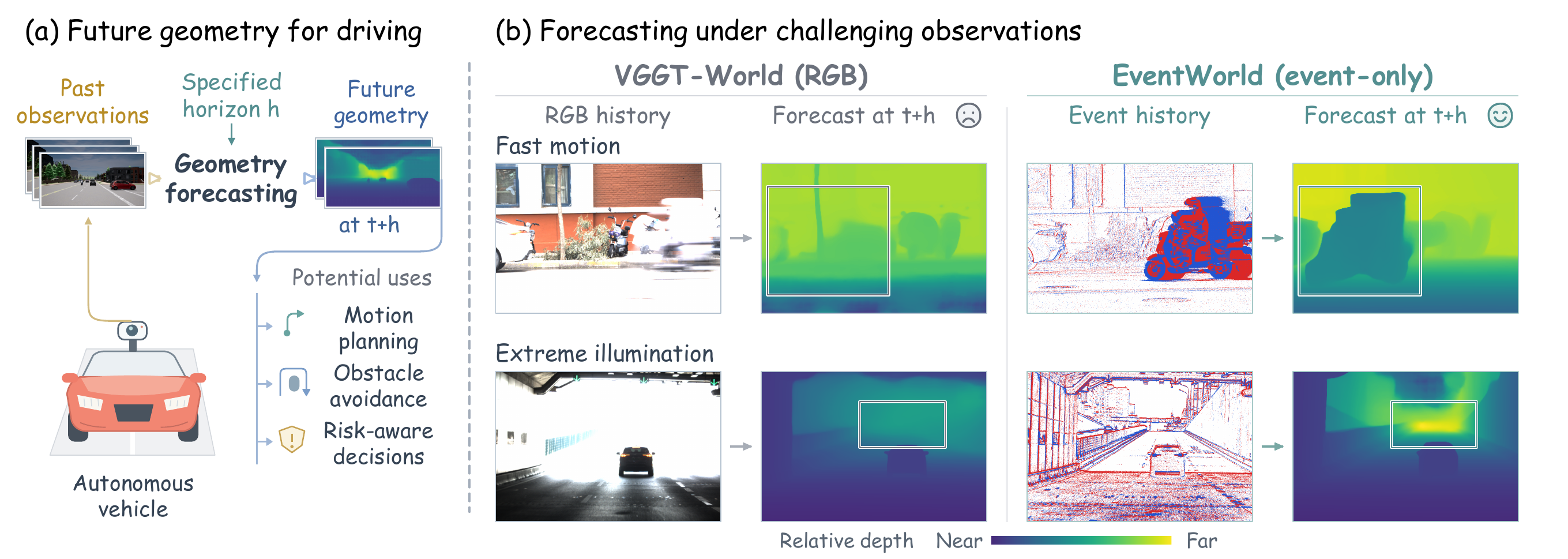}

    \captionsetup{hypcap=false}
    \captionof{figure}{
        \textbf{Forecasting future geometry from events alone.}
        (a) A forecast of the scene geometry at horizon $h$ helps an autonomous vehicle plan and avoid obstacles.
        (b) Forecasting becomes hard under fast motion and extreme illumination, where RGB frames lose scene details and RGB-based VGGT-World~\cite{sun2026vggtworld} misses the structure in the boxes.
        EventWorld forecasts this structure from events alone.
    }
    \label{fig1}
    \captionsetup{hypcap=true}
\end{strip}
\input{sec/0_abstract}

\input{sec/1_intro}

\input{sec/2_Related}

\input{sec/3_method}
\input{sec/4_experiments}

\input{sec/5_conclusion}

{
    \small
    \bibliographystyle{ieeenat_fullname}
    \bibliography{main}
}

\input{sec/X_suppl}

\end{document}

%% file: sec/0_abstract.tex
\begin{abstract}
Recent geometry world models accurately forecast future geometry from RGB videos. However, forecasting depends on scene motion, which RGB frames capture poorly under fast motion and extreme illumination. Event cameras instead respond directly to motion with microsecond temporal resolution and high dynamic range. In this paper, we propose EventWorld, a novel framework that exploits this property to forecast future geometry from events alone. Our key insight is that forecasting geometry requires scene structure and motion rather than appearance, and events alone carry both because they also occur at scene edges. Specifically, EventWorld extracts structure and motion features from events with pretrained encoders. Structure and motion are entangled in events, so EventWorld lets the structure guide how the motion is used. It then predicts future geometry at a queried horizon in a single forward pass. Its training needs no depth or pose labels because events are continuous in time and provide targets at any future horizon. Extensive experiments show that EventWorld reduces the average depth error by 19.1\% over the best RGB-based method. When transferred to real low-light scenes without fine-tuning, it reduces this error by 50.4\% over an RGB-based geometry world model. Code is available at \url{https://github.com/yan391/EventWorld}.
\end{abstract}

%% file: sec/1_intro.tex
\section{Introduction}
\label{sec:introduction}

A self-driving car must anticipate how the scene around it will evolve in order to plan safely~\cite{hu2021fiery,hu2022mile,hu2023uniad}. World models learn this ability by forecasting the future from past observations. While video world models forecast future frames~\cite{wang2024drivedreamer,gao2024vista}, recent geometry world models forecast future geometry such as depth and point clouds~\cite{sun2026vggtworld,noori2026geowm}, because planning depends on where obstacles and free space will be rather than on how they will look. These models already forecast accurately from RGB videos.

However, a forecast depends on how the scene moves, and RGB videos reveal this motion only through the differences between frames. Under fast motion and extreme illumination, which are common in driving, the frames are blurred or poorly exposed and the motion is captured poorly~\cite{gallego2019survey,gehrig2021dsec}. Event cameras instead respond directly to motion with microsecond temporal resolution and high dynamic range, although they record no absolute intensity or color~\cite{gallego2019survey,gehrig2024lowlatency}. Recent work therefore pairs events with an RGB frame, which supplies the appearance needed to generate future frames~\cite{liu2026unidynamics}.

In this paper, we propose EventWorld, a novel framework that forecasts future geometry from events alone. Our key insight is that forecasting geometry requires the structure of the scene and its motion rather than its appearance, and events alone carry both. Besides responding to motion, they occur at the edges of the scene and thus reveal its structure~\cite{gallego2019survey}, as shown by prior work that estimates optical flow~\cite{zhu2018evflownet,gehrig2021eraft} and depth~\cite{hidalgo2020e2depth,ren2026eventvggt} from events. Geometry world models removed appearance from what is predicted, and EventWorld also removes it from what is observed. As shown in Fig.~\ref{fig1}, it remains effective under fast motion and extreme illumination, where RGB frames lose scene details.

Forecasting from events alone raises two challenges. First, structure and motion are entangled in events, since the same events can be triggered by a near object moving slowly or by a far object moving fast. EventWorld therefore uses pretrained event encoders to extract geometric states as structure features and temporal features as motion features~\cite{ren2026eventvggt,mohammadi2025tespec}, and fuses them under geometry guidance. Rather than simply adding or concatenating the two, it lets the geometric state at each location guide how the temporal features are used, so that the same events are interpreted differently at different depths. Second, a forecast should stay accurate far ahead, whereas errors accumulate when the future is rolled out step by step~\cite{noori2026geowm}. EventWorld therefore predicts future geometry directly at a queried horizon in a single forward pass. Events also make such a predictor simple to supervise. They are continuous in time, so the geometric states of future events serve as targets at any horizon and no depth or pose labels are needed. In experiments, EventWorld achieves a lower depth error than RGB-based methods at a much higher speed.

In summary, our contributions are as follows.
\begin{itemize}
    \item We propose EventWorld, a novel framework that forecasts future geometry from events alone, built on the insight that events carry both scene structure and motion.
    \item We design a geometry-guided fusion that lets the scene structure guide how the motion in events is used, and a single-pass predictor that is trained at any horizon with targets from future events, without depth or pose labels.
    \item Extensive experiments show that EventWorld reduces the average depth error by 19.1\% over the best RGB-based method while running about 32 times faster, and transfers to real low-light scenes without fine-tuning.
\end{itemize}

%% file: sec/2_Related.tex
\section{Related Work}
\label{sec:related_work}

\subsection{From Video to Geometry World Models}
Video world models generate future frames and thus synthesize the full appearance of the scene~\cite{wang2024drivedreamer,yang2024genad,gao2024vista,ni2025maskgwm,xia2026drivelaw,yin2026holoworld}. Since planning does not need photorealistic frames, other methods forecast compact targets such as explicit 3D representations~\cite{min2024driveworld,zheng2024occworld,yang2024vidar,lee2026mogaf}, semantic maps~\cite{karypidis2025futurist}, or the features of vision foundation models~\cite{karypidis2025dinofore,zhou2025dinowm,boduljak2026vfmf}. Feed-forward geometry models recover depth, point clouds, and camera poses from images~\cite{wang2024dust3r,wang2025vggt}, and recent geometry world models build on them to forecast future geometry. VGGT-World~\cite{sun2026vggtworld} forecasts the latent states of such a model step by step, while GeoWM~\cite{noori2026geowm} forecasts explicit geometry directly at a queried horizon. Along this line, the prediction target has moved from appearance to geometry, whereas geometry world models still observe the scene through RGB videos. Different from these works, EventWorld forecasts future geometry from events alone.

\begin{figure*}[t]
    \centering
    \includegraphics[width=\textwidth]{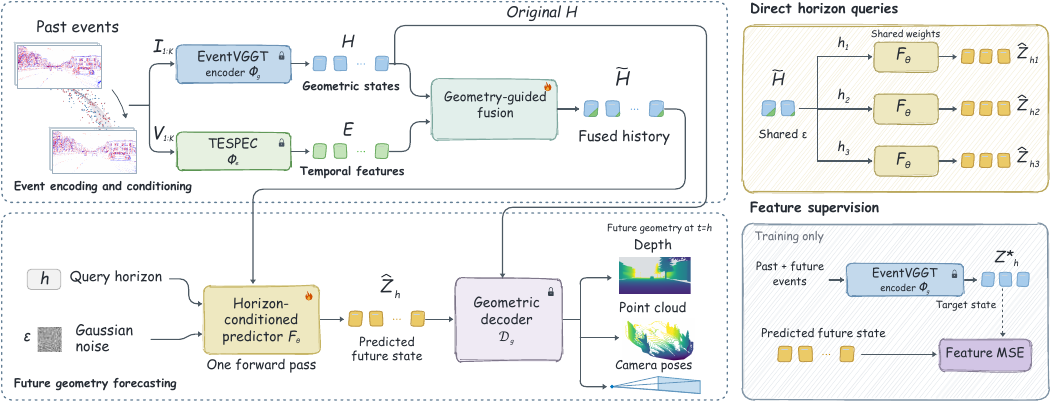}
    \caption{
    \textbf{Overview of EventWorld.}
        Two frozen encoders extract geometric states $H$ (structure) and temporal features $E$ (motion) from past events, and the geometry-guided fusion combines them into $\widetilde{H}$.
        The predictor $F_\theta$ then predicts the future geometric state $\hat{Z}_h$ at a queried horizon $h$ in a single forward pass, and the frozen decoder $\mathcal{D}_g$ decodes it with the original $H$ into future geometry.
        Training uses the geometric state of future events as the target and needs no depth or pose labels.
    }
    \label{fig2}
\end{figure*}

\subsection{Structure and Motion from Events}
Many methods show that events reveal both the structure and the motion of a scene. For structure, events support monocular depth estimation~\cite{hidalgo2020e2depth,hagenaars2025ondevice,liu2026depth,zhang2025hafunet} and 3D reconstruction with radiance fields or Gaussian splatting~\cite{rudnev2023eventnerf,wang2024evggs,kim2026e2egs}, and recent methods transfer the knowledge of image foundation models to events~\cite{bartolomei2025depthanyevent,zhu2025eventdam,bartolomei2026eventhub,ren2026eventvggt}. For motion, events support the estimation of optical flow~\cite{zhu2018evflownet,gehrig2021eraft,liu2025edcflow,liu2025seeing}, point tracks~\cite{hamann2025etap}, camera egomotion~\cite{zhao2025fulldof}, and 3D scene motion~\cite{han2026event3dmotion}. The same cues also help restore degraded videos and images in video super-resolution~\cite{kai2026evtexturepp,kai2025evdeblurvsr,kai2026seeing} and reflection removal~\cite{wang2026evreflection}. Temporal backbones~\cite{gehrig2023rvt,zubic2024ssm,hao2026eva} and self-supervised pretraining~\cite{mohammadi2025tespec,liang2025stp,chen2026scaleevent} further provide general event features. Different from these methods, which perceive or restore the observed scene, EventWorld builds on two such pretrained encoders~\cite{ren2026eventvggt,mohammadi2025tespec} and forecasts future geometry.

\subsection{Forecasting with Events}
Recent works also forecast the future with events. E-Motion~\cite{wu2024emotion} and E-TIDE~\cite{sen2026etide} predict future events from past ones, and F$^3$~\cite{das2026f3} learns an event representation with the same objective and shows that it preserves scene structure and motion. The closest work is UniDynamics~\cite{liu2026unidynamics}, which forecasts future frames, depth, and optical flow from events paired with an RGB frame that supplies the appearance needed for frame generation. Different from these works, EventWorld directly forecasts future geometry and uses events as its only input, because forecasting geometry requires scene structure and motion rather than appearance.

%% file: sec/3_method.tex
    \section{Method}
\label{sec:method}

As shown in Fig.~\ref{fig2}, EventWorld forecasts future geometry from past events alone. It extracts structure and motion features with two frozen pretrained encoders and fuses them under geometry guidance. A predictor then predicts the future geometric state at a queried horizon in a single forward pass, which a frozen decoder turns into depth, point clouds, and camera poses. The training targets come from future events, so no depth or pose labels are needed.

\subsection{Problem Formulation}
\label{sec:method_formulation}

Given the events observed up to the current time $t=0$, our goal is to forecast the scene geometry at a future time $t=h$, where $h$ is the queried horizon. We divide the past events into $K$ consecutive packets of duration $\Delta$ and consider horizons $h$ up to $h_{\max}$.

Each packet is converted into an event image $I_k$, which accumulates the events of each polarity, and an event tensor $V_k$, which further keeps their timing in several temporal bins. Two frozen pretrained encoders then extract the features
\begin{equation}
    H=\Phi_g(I_{1:K}),
    \qquad
    E=\operatorname{Align}\!\left(\Phi_e(V_{1:K})\right).
    \label{eq:dual_event_representation}
\end{equation}
Here, $\Phi_g$ consists of the first layers of EventVGGT~\cite{ren2026eventvggt} and outputs the geometric states $H\in\mathbb{R}^{K\times N\times C_g}$. Following VGGT-World~\cite{sun2026vggtworld}, the remaining layers form a frozen decoder $\mathcal{D}_g$ that decodes depth, point clouds, and camera poses from these states, so $H$ serves as the structure features. The second encoder $\Phi_e$ is the recurrent TESPEC model~\cite{mohammadi2025tespec} and outputs the temporal features $E\in\mathbb{R}^{K\times N_p\times C_e}$, which accumulate the temporal changes across the packets and serve as the motion features, and $\operatorname{Align}$ resamples them to the patch grid of $H$. Each geometric state consists of $N_p$ patch tokens and $N_s$ special tokens with $N=N_p+N_s$, written as $H=(H^{\mathrm p},H^{\mathrm s})$. The task thus becomes predicting the future geometric state $\hat Z_h\in\mathbb{R}^{N\times C_g}$, which $\mathcal{D}_g$ then decodes.

\begin{figure}[t]
    \centering
    \includegraphics[width=\linewidth]{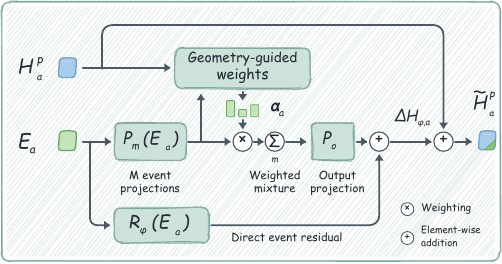}
    \caption{
        \textbf{Geometry-guided fusion.}
        At each patch $a$, the geometric state $H_a^{\mathrm{p}}$ guides the weights $\alpha_a$ that mix $M$ projections of the temporal features $E_a$, so that the same events are interpreted differently at different depths.
        A direct residual $R_\phi(E_a)$ adds the temporal features independently of geometry.
    }
    \label{fig3}
\end{figure}

\subsection{Geometry-Guided Fusion}
\label{sec:method_conditioning}

Structure and motion are entangled in events. The event rate at a pixel depends on how fast the scene moves across the image, which in turn depends on both the scene depth and the 3D motion. Therefore, the same events can be triggered by a near object moving slowly or by a far object moving fast, and the temporal features alone cannot separate the two cases. Since the geometric state encodes the local structure, we let it guide how the temporal features are used.

As shown in Fig.~\ref{fig3}, the fusion adds a residual to the patch tokens of the geometric states and keeps the special tokens unchanged,
\begin{equation}
    \widetilde H^{\mathrm p}=H^{\mathrm p}+\Delta H_\phi,
    \qquad
    \widetilde H^{\mathrm s}=H^{\mathrm s}.
    \label{eq:unified_conditioning}
\end{equation}
For each patch $a=(k,i,j)$ at position $(i,j)$ of packet $k$, the residual is computed as
\begin{equation}
    \begin{aligned}
        \alpha_a^{(m)}
        &=\operatorname{softmax}_m
          \left(
              s_\phi(H_a^{\mathrm p},P_m(E_a))+\beta_m
          \right),\\
        \Delta H_{\phi,a}
        &=R_\phi(E_a)+P_o\left(
            \sum_{m=1}^{M}\alpha_a^{(m)}P_m(E_a)
          \right).
    \end{aligned}
    \label{eq:geometry_guided_weights}
\end{equation}
The $M$ learned projections $P_m$ give $M$ interpretations of the temporal features. A scoring network $s_\phi$ scores each of them against the geometric state with a learned bias $\beta_m$, so the weights $\alpha_a^{(m)}$ mix them according to the local structure. In this way, the same events are interpreted differently at different depths. The output projection $P_o$ maps the mixture to the dimension of $H$, and the direct residual $R_\phi$ projects the temporal features to the same dimension independently of geometry. We set $M=3$ and give the full parameterization in Sec.~\ref{sec:supp_fusion}.

The fused history $\widetilde H$ is the input of the predictor, while the original $H$ is kept for the frozen decoder, which was trained on these states. Since the fusion does not depend on the horizon, $\widetilde H$ is computed once for all queried horizons.

\subsection{Single-Pass Forecasting at a Queried Horizon}
\label{sec:method_forecasting}

A forecast should stay accurate far ahead. However, a step-by-step rollout accumulates errors, and its cost grows with the horizon~\cite{noori2026geowm}. EventWorld therefore predicts the future geometric state directly at the queried horizon.

We adopt the predictor of VGGT-World~\cite{sun2026vggtworld} and initialize it from its pretrained weights. This transformer $F_\theta$ takes a noisy future state $X_\sigma$ with noise level $\sigma\in(0,1]$ and predicts the clean future state $F_\theta(X_\sigma,\widetilde H,h;\sigma)$, conditioned on the fused history $\widetilde H$ and the horizon $h$. To query a horizon, we encode $h$ with sinusoidal features and an MLP, and add this horizon embedding to the noise-level embedding that modulates every transformer block. The horizon embedding accepts continuous values of $h$. The rotary embeddings of VGGT-World further place the future tokens at time $h$ after the past ones.

At inference, the predictor starts from pure noise and predicts the future state in a single forward pass,
\begin{equation}
    \epsilon\sim\mathcal{N}(0,I),
    \qquad
    \hat Z_h=F_\theta(\epsilon,\widetilde H,h;1).
    \label{eq:single_pass_inference}
\end{equation}
Each horizon is thus predicted directly from the past events, without iterative denoising or intermediate predictions at other horizons, and the cost does not depend on $h$. Following VGGT-World~\cite{sun2026vggtworld}, the frozen decoder finally decodes the predicted state jointly with the original geometric states, $\mathcal{D}_g([H;\hat Z_h])$, and its output at the future slot gives the future depth, point cloud, and camera pose.

\subsection{Training with Targets from Future Events}
\label{sec:method_training}

Training this predictor requires a target at every queried horizon. Since events are continuous in time, a packet of future events can be taken at any horizon. For a horizon $h$, we convert the events in $(h-\Delta,h]$ into an event image $I_h$ and encode it together with the past event images using the frozen encoder,
\begin{equation}
    Z_h^*
    =\operatorname{sg}\left(
       [\Phi_g([I_{1:K};I_h])]_{\mathrm{future}}
    \right),
    \label{eq:teacher_future_state}
\end{equation}
where $\operatorname{sg}$ denotes stop-gradient and only the state at the future slot is kept. The joint encoding provides the sparse future packet with the context of the past ones. The future events are used only to build the target, while the input of the predictor still comes from the past events alone. Since the target is produced by a frozen pretrained encoder, training EventWorld needs no depth or pose labels.

Following flow matching~\cite{lipman2022flowmatching,sun2026vggtworld}, we build the noisy state by linear interpolation, $X_\sigma=(1-\sigma)Z_h^*+\sigma\epsilon$ with $\epsilon\sim\mathcal{N}(0,I)$, and train the predictor to recover the target,
\begin{equation}
    \mathcal{L}
    =\mathbb{E}_{h,\,\sigma\sim q_\sigma,\,\epsilon}\,
      \ell\left(
          F_\theta(X_\sigma,\widetilde H,h;\sigma),
          Z_h^*
      \right),
    \label{eq:feature_prediction_loss}
\end{equation}
where $\ell$ is the mean squared error over all tokens. The noise distribution $q_\sigma$ matters for single-pass forecasting. Under the base noise distribution $p_\sigma$, the pure-noise input $X_1=\epsilon$ receives little weight, although it is the only input used at inference. We therefore place half of the weight on pure noise, $q_\sigma=\tfrac12 p_\sigma+\tfrac12\delta_1$, where $\delta_1$ is a point mass at $\sigma=1$. This mixture directly supervises the prediction from pure noise and keeps the reconstruction from intermediate noise as an auxiliary objective. With the squared error, this prediction approaches the conditional mean of the future state. EventWorld thus gives a point forecast per horizon, and the noise input only keeps the interface of the pretrained predictor.

Only the fusion and the predictor are trained, while the encoders and the decoder stay frozen. The training schedule and the implementation details are given in Sec.~\ref{sec:implementation}.

%% file: sec/4_experiments.tex
\section{Experiments}
\label{sec:experiments}

We evaluate EventWorld on future depth, point-cloud, and camera-pose forecasting, then ablate its main designs, and finally discuss its robustness in low-light and high-speed scenes and its efficiency.

\begin{table*}[t]
\centering
\caption{
    \textbf{Future depth forecasting on EventScape~\cite{gehrig2021ramnet}.}
    $\delta_1$ is in percent, and \emph{Mean} averages the four horizons.
    EventWorld achieves the lowest AbsRel among all methods at every horizon.
    \textbf{Bold} and \underline{underlined} values mark the best and second-best results, respectively.
}
\label{table1}
\begingroup
\small
\setlength{\tabcolsep}{4.4pt}
\renewcommand{\arraystretch}{1.16}

\begin{tabular}{cc*{5}{rr}}
\toprule
\multirow{2}{*}{Method}
& \multirow{2}{*}{Input}
& \multicolumn{2}{c}{200\,ms}
& \multicolumn{2}{c}{400\,ms}
& \multicolumn{2}{c}{600\,ms}
& \multicolumn{2}{c}{800\,ms}
& \multicolumn{2}{c}{Mean} \\
\cmidrule(lr){3-4}
\cmidrule(lr){5-6}
\cmidrule(lr){7-8}
\cmidrule(lr){9-10}
\cmidrule(lr){11-12}
& & AbsRel$\downarrow$ & $\delta_1\uparrow$
  & AbsRel$\downarrow$ & $\delta_1\uparrow$
  & AbsRel$\downarrow$ & $\delta_1\uparrow$
  & AbsRel$\downarrow$ & $\delta_1\uparrow$
  & AbsRel$\downarrow$ & $\delta_1\uparrow$ \\
\midrule

Copy-last & Event
& 0.1202 & 88.90
& 0.1616 & 80.98
& 0.1903 & 72.26
& 0.2122 & 71.04
& 0.1711 & 78.30 \\
\midrule

DINO-Foresight~\cite{karypidis2025dinofore}
& \multirow{4}{*}{RGB}
& 0.2066 & 73.52
& 0.2715 & 74.39
& 0.3405 & 71.19
& 0.4186 & 68.39
& 0.3093 & 71.87 \\

VFMF~\cite{boduljak2026vfmf} &
& 0.1898 & 73.46
& 0.2137 & 70.96
& 0.2639 & 67.02
& 0.3366 & 64.77
& 0.2510 & 69.05 \\

VGGT-World~\cite{sun2026vggtworld} &
& 0.0917 & \underline{93.81}
& 0.1131 & \textbf{91.87}
& 0.1862 & 79.52
& 0.1645 & 83.14
& 0.1389 & 87.09 \\

DriveLaW~\cite{xia2026drivelaw} &
& \underline{0.0796} & \textbf{94.41}
& \underline{0.1090} & \underline{91.76}
& \underline{0.1280} & \underline{89.14}
& \underline{0.1515} & \underline{85.36}
& \underline{0.1170} & \textbf{90.17} \\
\midrule

DINO-Foresight~\cite{karypidis2025dinofore}
& \multirow{5}{*}{Event}
& 0.6518 & 18.03
& 0.6524 & 18.82
& 0.6567 & 18.93
& 0.6604 & 20.05
& 0.6553 & 18.96 \\

VFMF~\cite{boduljak2026vfmf} &
& 0.3309 & 57.63
& 0.3204 & 61.22
& 0.3252 & 58.90
& 0.3388 & 58.48
& 0.3289 & 59.06 \\

DriveLaW~\cite{xia2026drivelaw} &
& 0.3510 & 63.81
& 0.3190 & 56.49
& 0.2331 & 65.27
& 0.2431 & 64.54
& 0.2866 & 62.53 \\

VGGT-World~\cite{sun2026vggtworld} &
& 0.1643 & 73.52
& 0.1739 & 71.03
& 0.1904 & 67.97
& 0.2168 & 62.90
& 0.1863 & 68.85 \\

\addlinespace[2pt]
\textbf{EventWorld (Ours)} &
& \textbf{0.0789} & 93.49  
& \textbf{0.0854} & 91.74
& \textbf{0.1003} & \textbf{89.20}
& \textbf{0.1139} & \textbf{86.09}
& \textbf{0.0946} & \underline{90.13} \\
\bottomrule
\end{tabular}

\endgroup
\end{table*}

\begin{figure*}[t]
    \centering
    \includegraphics[width=\textwidth]{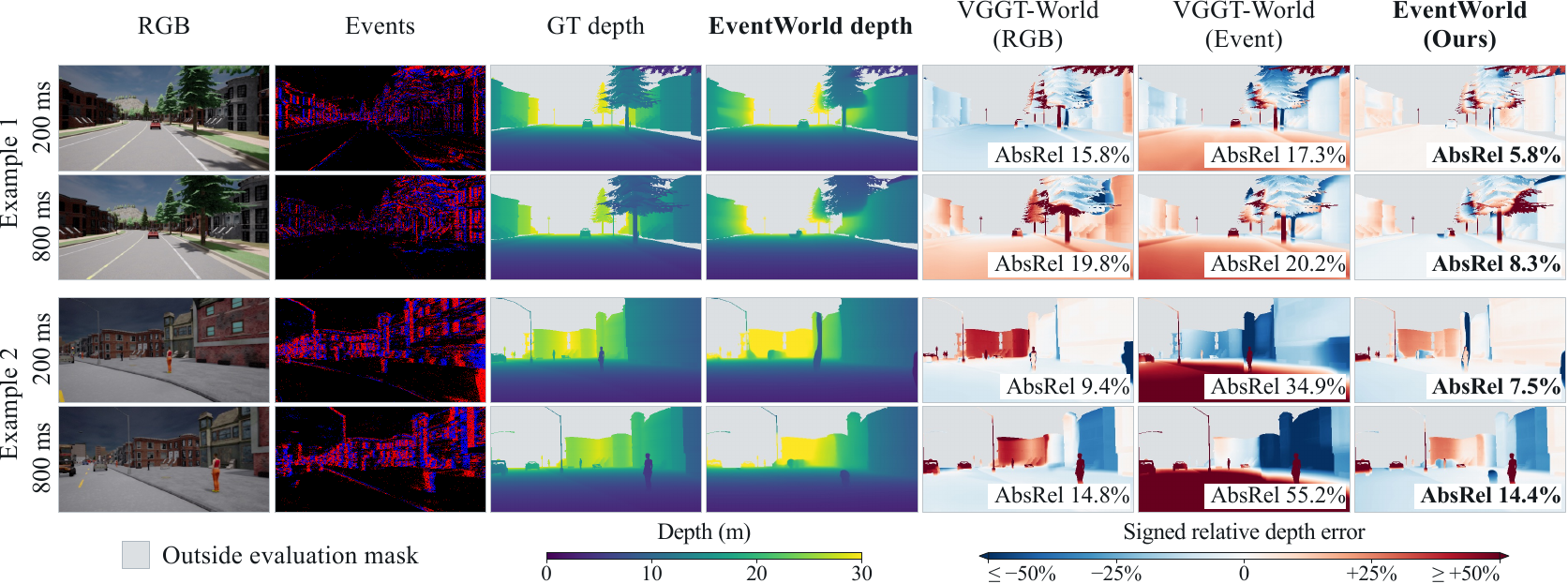}
    \caption{
        \textbf{Qualitative depth forecasting on EventScape~\cite{gehrig2021ramnet}.}
        For two examples at horizons of 200 and 800\,ms, we show the RGB frame and events at the target time, the ground-truth and forecast depth, and the signed relative depth error of each method.
        Blue and red mean underestimated and overestimated depth.
        EventWorld gives the lowest AbsRel in all four cases.
    }
    \label{fig4}
\end{figure*}

\begin{table*}[t]
\centering
\caption{
    \textbf{Future point-cloud forecasting on EventScape~\cite{gehrig2021ramnet}.}
    Accuracy (Acc.), completeness (Comp.), and Chamfer distance (CD) are measured against references back-projected from the ground-truth depth and normalized by the RMS radius of the reference.
    $F_{1\%}$ is the F-score in percent at a threshold of 1\% of this radius, and \emph{Mean} averages the two horizons.
    EventWorld achieves the best average Acc., CD, and $F_{1\%}$ among all methods.
    \textbf{Bold} and \underline{underlined} values mark the best and second-best results, respectively.
}
\label{table2}
\begingroup
\fontsize{9}{10.5}\selectfont
\setlength{\tabcolsep}{3pt}
\renewcommand{\arraystretch}{1.16}
\resizebox{\linewidth}{!}{%
\begin{tabular}{@{}cc*{3}{cccc}@{}}
\toprule
\multirow{2}{*}{Method} & \multirow{2}{*}{Input} & \multicolumn{4}{c}{200\,ms} & \multicolumn{4}{c}{800\,ms} & \multicolumn{4}{c}{Mean} \\
\cmidrule(lr){3-6}\cmidrule(lr){7-10}\cmidrule(lr){11-14}
& & Acc.$\downarrow$ & Comp.$\downarrow$ & CD$\downarrow$ & $F_{1\%}\uparrow$ & Acc.$\downarrow$ & Comp.$\downarrow$ & CD$\downarrow$ & $F_{1\%}\uparrow$ & Acc.$\downarrow$ & Comp.$\downarrow$ & CD$\downarrow$ & $F_{1\%}\uparrow$ \\
\midrule
Copy-last & Event & 0.0651 & 0.0553 & 0.0602 & 35.37 & 0.1239 & 0.0771 & 0.1005 & 24.43 & 0.0945 & 0.0662 & 0.0804 & 29.90 \\
\midrule
DINO-Foresight~\cite{karypidis2025dinofore} & \multirow{4}{*}{RGB} & 0.1970 & 0.0616 & 0.1293 & 28.62 & 0.5123 & 0.0739 & 0.2931 & 29.13 & 0.3546 & 0.0678 & 0.2112 & 28.88 \\
VFMF~\cite{boduljak2026vfmf} &  & 0.1388 & 0.0636 & 0.1012 & 19.55 & 0.3113 & 0.0789 & 0.1951 & 12.39 & 0.2251 & 0.0713 & 0.1482 & 15.97 \\
VGGT-World~\cite{sun2026vggtworld} &  & 0.0535 & \underline{0.0367} & 0.0451 & 43.90 & 0.0976 & 0.0587 & 0.0781 & 30.81 & 0.0755 & \underline{0.0477} & 0.0616 & 37.36 \\
DriveLaW~\cite{xia2026drivelaw} &  & \underline{0.0503} & \textbf{0.0350} & \textbf{0.0427} & \textbf{46.70} & 0.0973 & \textbf{0.0532} & \underline{0.0753} & \underline{34.41} & \underline{0.0738} & \textbf{0.0441} & \underline{0.0590} & \underline{40.55} \\
\midrule
DINO-Foresight~\cite{karypidis2025dinofore} & \multirow{5}{*}{Event} & 0.2823 & 0.1858 & 0.2340 & 2.17 & 0.3256 & 0.1684 & 0.2470 & 2.32 & 0.3040 & 0.1771 & 0.2405 & 2.24 \\
VFMF~\cite{boduljak2026vfmf} &  & 0.2663 & 0.0777 & 0.1720 & 14.33 & 0.2847 & 0.0841 & 0.1844 & 17.24 & 0.2755 & 0.0809 & 0.1782 & 15.78 \\
DriveLaW~\cite{xia2026drivelaw} &  & 0.2611 & 0.1376 & 0.1993 & 20.77 & \underline{0.0878} & 0.1296 & 0.1087 & 19.28 & 0.1745 & 0.1336 & 0.1540 & 20.02 \\
VGGT-World~\cite{sun2026vggtworld} &  & 0.0665 & 0.1363 & 0.1014 & 20.89 & 0.0897 & 0.1387 & 0.1142 & 13.46 & 0.0781 & 0.1375 & 0.1078 & 17.18 \\
\addlinespace[2pt]
\textbf{EventWorld (Ours)} &  & \textbf{0.0468} & 0.0429 & \underline{0.0448} & \underline{46.54} & \textbf{0.0664} & \underline{0.0568} & \textbf{0.0616} & \textbf{42.75} & \textbf{0.0566} & 0.0498 & \textbf{0.0532} & \textbf{44.65} \\
\bottomrule
\end{tabular}}
\endgroup
\end{table*}

\begin{figure*}[t]
    \centering
    \includegraphics[width=\textwidth]{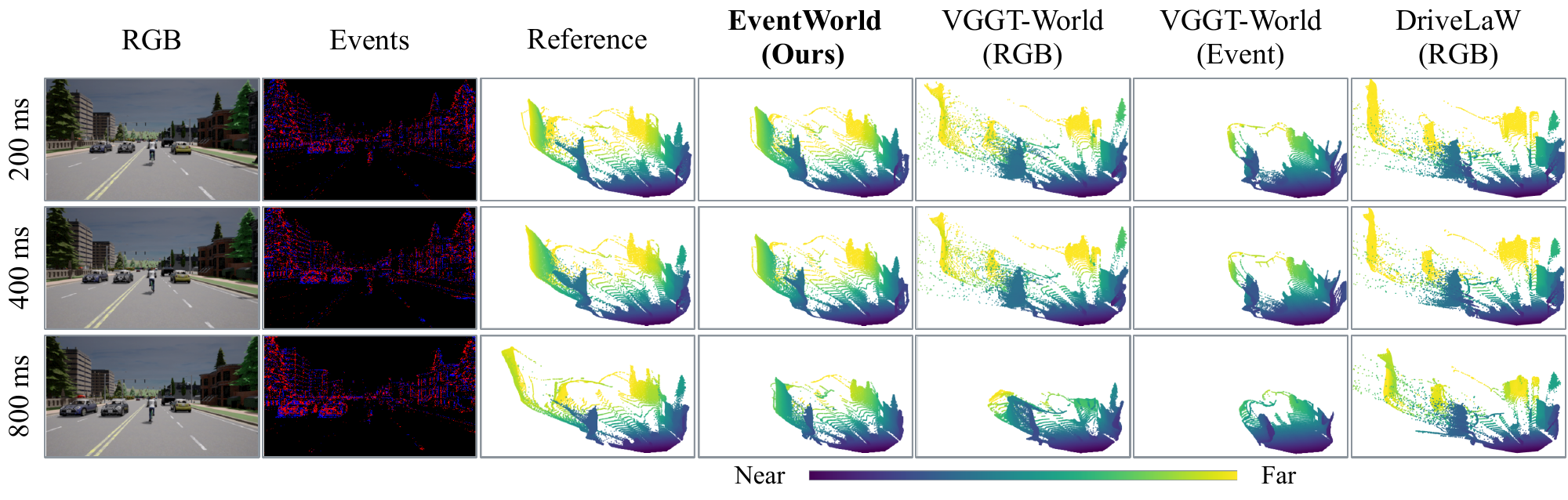}
    \caption{
        \textbf{Qualitative point-cloud forecasting on EventScape~\cite{gehrig2021ramnet}.}
        One example at 200, 400, and 800\,ms, colored from near to far.
        The reference is back-projected from the depth annotation.
        EventWorld better preserves the scene layout than both VGGT-World~\cite{sun2026vggtworld} variants.
    }
    \label{fig5}
\end{figure*}

\subsection{Experimental Setup}
\label{sec:experimental_setup}

\noindent\textbf{Datasets.} We train EventWorld on the events of the synthetic EventScape dataset~\cite{gehrig2021ramnet} with 7,603 windows and evaluate depth and point-cloud forecasting on 238 windows. We then apply the same model without fine-tuning to three real datasets. They are low-light scenes from DSEC~\cite{gehrig2021dsec} (83 windows) and high-speed scenes from PEOD~\cite{cui2026peod} (73 windows) for depth forecasting, and driving scenes from M3ED~\cite{chaney2023m3ed} (138 windows) for camera-pose forecasting. Each window covers the past events and the future targets with more than 20 time steps at the frame rate of each dataset. The ground truth is the depth annotation on EventScape, the depth converted from the official disparity on DSEC, and the official poses on M3ED. The reference point clouds on EventScape are back-projected from the depth annotation. Since PEOD provides no depth annotation, we use the depth predicted by EventVGGT~\cite{ren2026eventvggt} from the events at the target time as pseudo-references.

\noindent\textbf{Metrics.} For depth, we report AbsRel and $\delta_1$~\cite{sun2026vggtworld} on non-sky pixels within 30\,m, after aligning each prediction to the reference by the median scale. The scores are averaged per recording and then across recordings. For point clouds, we back-project the predicted depth after the same alignment and report accuracy, completeness, Chamfer distance (CD), and F-score. The distances are normalized by the RMS radius of the reference, and the F-score threshold is 1\% of this radius. For camera poses, we report the absolute trajectory error (ATE), relative translation error (RTE), and relative rotation error (RRE) after one alignment per window.

\noindent\textbf{Baselines.} We compare EventWorld with four RGB-based methods. DINO-Foresight~\cite{karypidis2025dinofore} and VFMF~\cite{boduljak2026vfmf} forecast the features of vision foundation models. VGGT-World~\cite{sun2026vggtworld} is a geometry world model, and DriveLaW~\cite{xia2026drivelaw} is a video world model whose predicted frames are converted into geometry by VGGT~\cite{wang2025vggt}. For a fair comparison, we fine-tune all four methods on the RGB frames of EventScape. We also adapt each of them to events by fine-tuning it on EventScape with three-channel event images as input. On the real datasets, the baselines are also tested without further fine-tuning. Copy-last repeats the last observed geometry.

\subsection{Implementation Details}
\label{sec:implementation}

On EventScape, we use $K=3$ past packets of $\Delta=50$\,ms at a resolution of $252\times504$. The geometric state is the output of the fifth frame-attention block of EventVGGT, taken before its paired global-attention block. Training horizons range from 100\,ms to $h_{\max}=800$\,ms at 50\,ms intervals, and each update samples one horizon from each of three ranges. The predictor is initialized from the KITTI weights of VGGT-World~\cite{sun2026vggtworld}, while its horizon embedding and the fusion are trained from scratch. We first train the fusion and the predictor jointly with AdamW, using a learning rate of $10^{-5}$ for the pretrained weights and $10^{-4}$ for the new ones. We then refine only the mixture in the fusion, which consists of the projections, the scoring network, and the output projection, with a learning rate of $3\times10^{-5}$. The weight decay is 0.05 and the effective batch size is one window. Training runs on a single NVIDIA A100 GPU. We detail the pretrained checkpoints, decoder configuration, and training schedules in Sec.~\ref{sec:supp_implementation}, and the dataset splits and point-cloud alignment in Sec.~\ref{sec:supp_evaluation}.

\begin{table}[t]
    \centering
    \caption{
        \textbf{Future camera-pose forecasting on M3ED~\cite{chaney2023m3ed}.}
        EventWorld is tested without fine-tuning.
        \textbf{Bold} and \underline{underlined} values mark the best and second-best results, respectively.
    }
    \label{table3}
    \footnotesize
    \setlength{\tabcolsep}{5pt}
    \renewcommand{\arraystretch}{1.1}
    \resizebox{\linewidth}{!}{%
    \begin{tabular}{lcccc}
        \toprule
        Method & Input & ATE (m)$\downarrow$ & RTE (m)$\downarrow$ & RRE ($^\circ$)$\downarrow$ \\
        \midrule
        VGGT-World~\cite{sun2026vggtworld} & RGB & 0.1289 & 0.1538 & 0.9222 \\
        DriveLaW~\cite{xia2026drivelaw} & RGB & \underline{0.1039} & \underline{0.1423} & \underline{0.8451} \\
        \midrule
        DriveLaW~\cite{xia2026drivelaw} & Event & 0.1591 & 0.1932 & 1.3895 \\
        VGGT-World~\cite{sun2026vggtworld} & Event & 0.2375 & 0.5222 & 2.0649 \\
        \textbf{EventWorld (Ours)} & Event & \textbf{0.0973} & \textbf{0.1144} & \textbf{0.7895} \\
        \bottomrule
    \end{tabular}%
    }
\end{table}

\begin{figure}[t]
    \centering
    \includegraphics[width=\linewidth]{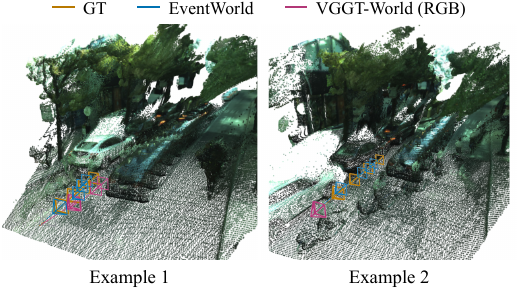}
    \caption{
        \textbf{Zero-shot camera-pose forecasting on M3ED~\cite{chaney2023m3ed}.}
        Ground-truth and forecast camera poses up to 800\,ms in two driving examples.
        EventWorld follows the ground truth more closely than the RGB-based VGGT-World~\cite{sun2026vggtworld}.
    }
    \label{fig6}
\end{figure}

\subsection{Main Results}
\label{sec:main_results}

\noindent\textbf{Future Depth Forecasting.} We compare depth forecasting on EventScape at four horizons in Tab.~\ref{table1}. EventWorld achieves the lowest AbsRel among all methods at every horizon. Compared with DriveLaW, the best RGB-based method, it reduces the average AbsRel by 19.1\% with a comparable average $\delta_1$ (90.13\% versus 90.17\%). The two methods are close at 200\,ms, while the reduction exceeds 21\% at longer horizons and reaches 24.8\% at 800\,ms. From 200 to 800\,ms, the AbsRel of EventWorld increases by 0.0350, which is less than half of the increase of DriveLaW (0.0719). EventWorld also achieves the highest $\delta_1$ at 600 and 800\,ms. In contrast, the baselines become much less accurate once their RGB input is replaced by events, and all of them fall behind Copy-last on average. Compared with the event-adapted VGGT-World, which is the best of them, EventWorld reduces the average AbsRel by 49.2\%. Therefore, forecasting from events alone is not a simple change of input, and it benefits from the designs of EventWorld. As shown in Fig.~\ref{fig4}, EventWorld also gives the lowest error in both examples at both horizons.

\noindent\textbf{Future Point-Cloud Forecasting.} We compare point-cloud forecasting at 200 and 800\,ms in Tab.~\ref{table2}. EventWorld achieves the best average accuracy, CD, and F-score among all methods. Compared with DriveLaW, it reduces the average CD by 9.8\% and raises the average F-score from 40.55\% to 44.65\%. At 800\,ms, EventWorld raises the best F-score among the baselines from 34.41\% to 42.75\%. It also outperforms all event-adapted baselines on every metric at both horizons, and reduces the average CD of the event-adapted VGGT-World by 50.6\%. As shown in Fig.~\ref{fig5}, EventWorld better preserves the scene layout than both VGGT-World variants at all three horizons.

\noindent\textbf{Future Camera-Pose Forecasting.} We further examine whether the predicted geometric state carries the future camera motion, and test EventWorld on M3ED without fine-tuning. In Tab.~\ref{table3}, EventWorld achieves the lowest ATE, RTE, and RRE. Compared with DriveLaW, the best RGB-based method, it reduces the three errors by 6.4\%, 19.6\%, and 6.6\%, respectively. As in depth forecasting, both baselines become less accurate once their RGB input is replaced by events. Compared with the event-adapted DriveLaW, which is the better of the two, the reductions rise to 38.8\%, 40.8\%, and 43.2\%. As shown in Fig.~\ref{fig6}, the poses of EventWorld follow the ground truth closely, whereas those of the RGB-based VGGT-World stay near the starting point in the second example and miss the forward motion. Since EventWorld is trained without pose labels, the predicted geometric state thus also captures the future camera motion.

\begin{table}[t]
    \centering
    \caption{
        \textbf{Ablation study on EventScape~\cite{gehrig2021ramnet}.}
        Each group varies one component, and the default setting is marked in gray.
        \textbf{Bold} values mark the best result in each group.
    }
    \label{table4}
    \footnotesize
    \setlength{\tabcolsep}{5pt}
    \renewcommand{\arraystretch}{1.1}
    \resizebox{\linewidth}{!}{%
    \begin{tabular}{lcccc}
        \toprule
        \multirow{2}{*}{Variant}
        & \multicolumn{2}{c}{200\,ms}
        & \multicolumn{2}{c}{800\,ms} \\
        \cmidrule(lr){2-3}
        \cmidrule(lr){4-5}
        & AbsRel$\downarrow$ & $\delta_1$ (\%)$\uparrow$
        & AbsRel$\downarrow$ & $\delta_1$ (\%)$\uparrow$ \\
        \midrule
        \multicolumn{5}{l}{\emph{Number of past event packets}} \\
        \quad $K=1$ & 0.0833 & 92.77 & 0.1156 & 85.32 \\
        \quad $K=2$ & 0.0807 & 92.71 & 0.1160 & 85.32 \\
        \rowcolor{black!7}
        \quad $K=3$ & \textbf{0.0789} & 93.49 & \textbf{0.1139} & 86.09 \\
        \quad $K=4$ & 0.0814 & \textbf{93.53} & 0.1143 & \textbf{86.18} \\
        \midrule
        \multicolumn{5}{l}{\emph{Temporal features}} \\
        \quad Removed  & 0.1110 & 89.44 & 0.1557 & 80.49 \\
        \rowcolor{black!7}
        \quad Used & \textbf{0.0789} & \textbf{93.49} & \textbf{0.1139} & \textbf{86.09} \\
        \midrule
        \multicolumn{5}{l}{\emph{Fusion}} \\
        \quad Addition & 0.0817 & 90.12 & 0.1207 & 82.67 \\
        \quad Concatenation + MLP & 0.0805 & 93.27 & 0.1173 & 84.96 \\
        \rowcolor{black!7}
        \quad Geometry-guided & \textbf{0.0789} & \textbf{93.49} & \textbf{0.1139} & \textbf{86.09} \\
        \midrule
        \multicolumn{5}{l}{\emph{Forecasting}} \\
        \quad Step-by-step rollout & 0.1012 & 91.06 & 0.2185 & 61.80 \\
        \rowcolor{black!7}
        \quad Direct horizon queries & \textbf{0.0789} & \textbf{93.49} & \textbf{0.1139} & \textbf{86.09} \\
        \bottomrule
    \end{tabular}%
    }
\end{table}

\subsection{Ablation Study}
\label{sec:ablation}

We report the ablation results on EventScape in Tab.~\ref{table4}. We first vary the number of past packets $K$. A single packet of 50\,ms already gives an AbsRel of 0.0833 at 200\,ms, so EventWorld does not need a long history. Its AbsRel of 0.1156 at 800\,ms is also lower than that of all baselines in Tab.~\ref{table1}. Three packets give the lowest AbsRel at both horizons, and a fourth packet brings no further gain in AbsRel, so we use $K=3$. We then examine the temporal features. Without them, the AbsRel rises from 0.0789 to 0.1110 at 200\,ms and from 0.1139 to 0.1557 at 800\,ms, which shows that the predictor relies on the motion features and not only on the geometric states. For the fusion, the geometry-guided fusion outperforms both addition and concatenation followed by an MLP on both metrics, with a larger margin at 800\,ms. Compared with addition, it raises the $\delta_1$ at 800\,ms from 82.67\% to 86.09\%. Finally, we replace direct prediction with a step-by-step rollout of 50\,ms steps. Direct prediction reduces the AbsRel by 22.0\% at 200\,ms and 47.9\% at 800\,ms, where the rollout is even less accurate than Copy-last in Tab.~\ref{table1}. The $\delta_1$ of the rollout also drops to 61.80\% at 800\,ms, while direct prediction keeps 86.09\%. This confirms that errors accumulate when the future is rolled out step by step.

\begin{figure}[t]
    \centering
    \includegraphics[width=\linewidth]{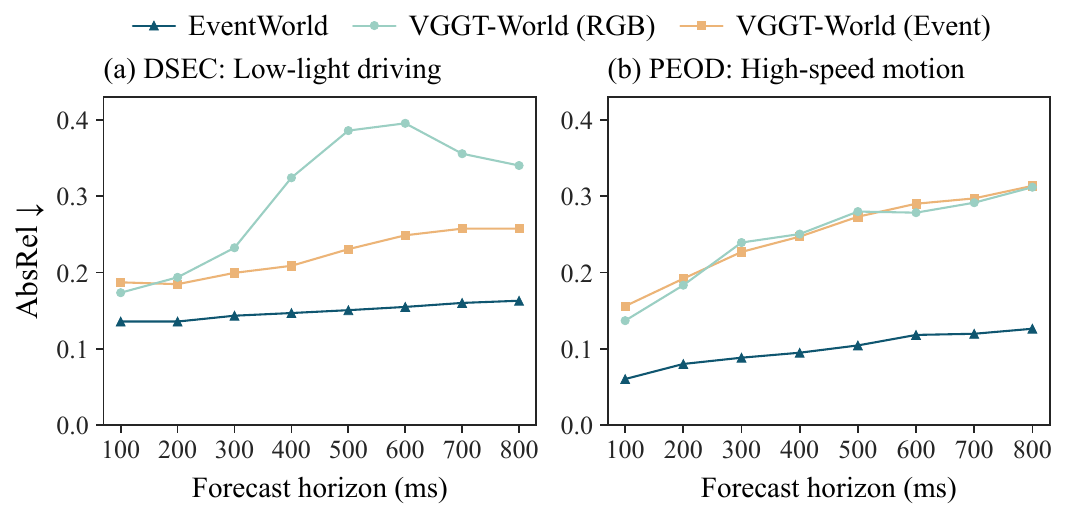}
    \caption{
        \textbf{Zero-shot depth forecasting in low-light and high-speed scenes.}
        Without fine-tuning, EventWorld trained on EventScape~\cite{gehrig2021ramnet} achieves the lowest AbsRel at every horizon on (a) DSEC~\cite{gehrig2021dsec} and (b) PEOD~\cite{cui2026peod}.
        PEOD errors are measured against pseudo-references from EventVGGT~\cite{ren2026eventvggt}.
    }
    \label{fig7}
\end{figure}

\begin{figure}[t]
    \centering
    \includegraphics[width=\linewidth]{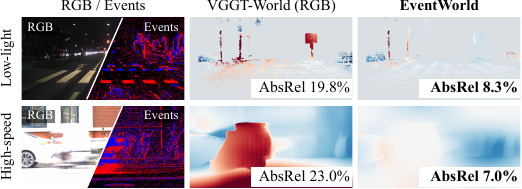}
    \caption{
        \textbf{Depth errors in low-light and high-speed scenes.}
        Signed relative depth errors at 400\,ms on DSEC~\cite{gehrig2021dsec} (top) and PEOD~\cite{cui2026peod} (bottom), with the colors of Fig.~\ref{fig4}.
        The RGB frame is dark or blurred, whereas the events still reveal the scene structure.
    }
    \label{fig8}
\end{figure}

\subsection{Discussion}
\label{sec:discussion}

\noindent\textbf{Low-Light and High-Speed Scenes.} RGB frames lose scene details under extreme illumination and fast motion, so we examine whether EventWorld remains effective in such scenes. As shown in Fig.~\ref{fig7}, EventWorld achieves the lowest AbsRel at every horizon from 100 to 800\,ms on both DSEC and PEOD. Averaged over the horizons, it reduces the AbsRel of the RGB-based VGGT-World by 50.4\% on DSEC and 59.8\% on PEOD, which is larger than the 31.9\% on EventScape. It also reduces the AbsRel of the event-adapted VGGT-World by 32.9\% and 60.3\%. As shown in Fig.~\ref{fig8}, the RGB frame is dark in the low-light scene and blurred in the high-speed scene, which leads to an AbsRel of 19.8\% and 23.0\% for the RGB-based forecast. The events still reveal the scene structure, and EventWorld keeps the AbsRel at 8.3\% and 7.0\% in the two scenes.

\begin{figure}[t]
    \centering
    \includegraphics[width=\linewidth]{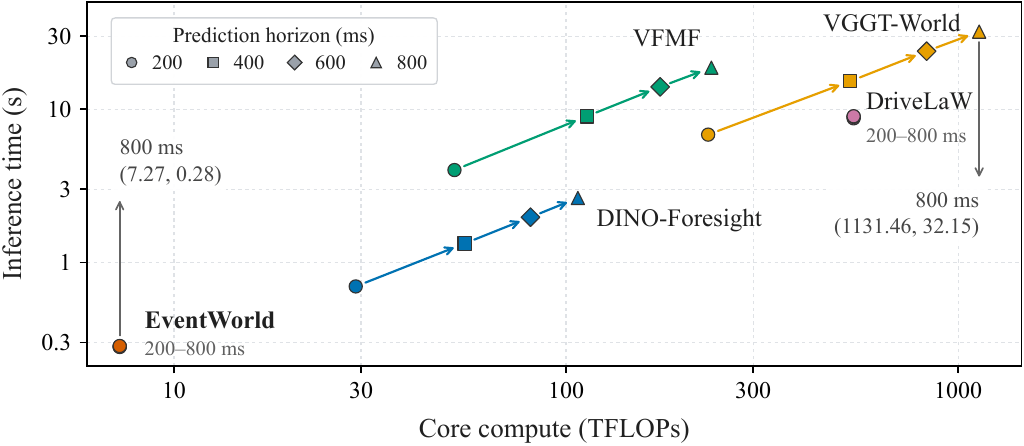}
    \caption{
        \textbf{Computational efficiency.}
        Core compute and inference time for horizons of 200--800\,ms on an NVIDIA A100, in logarithmic scale.
        EventWorld is the fastest at every horizon, and its cost does not grow with the horizon.
    }
    \label{fig9}
\end{figure}

\noindent\textbf{Computational Efficiency.} As shown in Fig.~\ref{fig9}, EventWorld takes about 0.28\,s at every horizon, since each horizon is predicted in a single forward pass. The encoders and the fusion also run only once, so each additional horizon costs one pass of the predictor and the decoder. In contrast, the cost of the methods that roll out the future grows with the horizon, and EventWorld is 113.2 times faster than VGGT-World at 800\,ms. It is also about 32 times faster than DriveLaW, the most accurate RGB-based method.

\noindent\textbf{Limitations and Future Work.} EventWorld produces a point forecast per horizon and does not model future uncertainty, which we plan to address with probabilistic forecasting. Moreover, events are triggered only by brightness changes, so little is observed when both the camera and the scene are static, and a longer memory of the past geometry may help. Since its training needs no depth or pose labels, we will also train EventWorld on large unlabeled real event data from diverse driving scenes.

%% file: sec/5_conclusion.tex
\section{Conclusion}
\label{sec:conclusion}

In this paper, we present EventWorld, a novel framework that forecasts future geometry from events alone. It builds on the insight that forecasting geometry requires scene structure and motion rather than appearance, and events carry both. EventWorld fuses the structure and motion features of events under geometry guidance and predicts the future geometric state at a queried horizon in a single forward pass. Its training takes targets from future events and needs no depth or pose labels. Extensive experiments show that EventWorld reduces the average depth error by 19.1\% over the best RGB-based method while running about 32 times faster, and that it transfers to real low-light and high-speed scenes without fine-tuning. Therefore, events alone can serve as the observation of a geometry world model.

\section*{Acknowledgments}
This work was supported in part by the National Natural Science Foundation of China under Grants 62472399 and 62021001, and in part by the Open Fund of APKL of BIIP, IAI, Hefei Comprehensive National Science Center under Grant 24YGXT003.

%% file: sec/X_suppl.tex
\clearpage
\appendix
\maketitlesupplementary
\setcounter{equation}{0}
\setcounter{figure}{0}
\setcounter{table}{0}
\renewcommand{\theHequation}{supp.\arabic{equation}}
\renewcommand{\theHfigure}{supp.\arabic{figure}}
\renewcommand{\theHtable}{supp.\arabic{table}}
\renewcommand{\theequation}{S\arabic{equation}}
\renewcommand{\thefigure}{S\arabic{figure}}
\renewcommand{\thetable}{S\arabic{table}}
\renewcommand{\dbltopfraction}{0.85}
\renewcommand{\dblfloatpagefraction}{0.7}
\renewcommand{\textfraction}{0.06}
\makeatletter
\setlength{\@dblfptop}{0pt}
\setlength{\@dblfpsep}{20pt}
\makeatother
\raggedbottom
\clubpenalty=10000
\widowpenalty=10000
\makeatletter
\@clubpenalty=\clubpenalty
\makeatother

\noindent
EventWorld forecasts future geometry from events alone. It fuses the structure and motion features of events under geometry guidance and predicts the future geometric state at a queried horizon in a single forward pass, trained with targets from future events. In this appendix, we first give the full parameterization of these designs in Sec.~\ref{sec:supp_method}. We then describe the training details, dataset splits, evaluation protocols, and baselines in Sec.~\ref{sec:supp_experiments}. Finally, since the main paper reports each task at selected horizons, we complete the results across horizons in Sec.~\ref{sec:supp_results} for depth, point-cloud, and camera-pose forecasting and for the ablations. Figures, tables, and equations in this appendix are numbered with the prefix S, and all other numbers refer to the main paper.

\section{Method Details}
\label{sec:supp_method}

\subsection{Geometry-Guided Fusion}
\label{sec:supp_fusion}

The geometry-guided fusion in Sec.~\ref{sec:method_conditioning} lets the geometric state at each patch guide how the temporal features are used. We give its full parameterization here. As in Eq.~\eqref{eq:dual_event_representation}, the frozen encoder $\Phi_g$ takes the event images $I_{1:K}$, the frozen encoder $\Phi_e$ takes the event tensors $V_{1:K}$, and the output of $\Phi_e$ is resampled to the patch grid of $H$. With the $252\times504$ input on EventScape~\cite{gehrig2021ramnet}, each geometric state contains $N_p=648$ patch tokens on an $18\times36$ grid and $N_s=5$ special tokens. At each patch $a=(k,i,j)$, the geometric state $H_a^{\mathrm p}$ has $C_g=1024$ channels and the temporal feature $E_a$ has $C_e=96$ channels.

The $M=3$ projections $P_m$ map the temporal feature to a common 128-dimensional space and differ in their input width. Let $\operatorname{Rep}_{r}(E_a)$ concatenate $r$ copies of $E_a$ along the channel dimension. Each projection applies its own LayerNorm and an affine layer,
\begin{equation}
    P_m(E_a)
    = W_m \operatorname{LN}_m
      \bigl(\operatorname{Rep}_{r_m}(E_a)\bigr) + b_m,
    \label{eq:supp_fusion_projection}
\end{equation}
where $(r_1,r_2,r_3)=(1,2,4)$, so the three projections take 96, 192, and 384 input channels. The geometric state is mapped to the same space with a separate LayerNorm and affine layer, $g_a=W_g\operatorname{LN}_g(H_a^{\mathrm p})+b_g$.

The scoring network $s_\phi$ is shared by the $M$ projections and scores each of them against the geometric state,
\begin{equation}
    s_\phi\bigl(H_a^{\mathrm p},P_m(E_a)\bigr)
    = q_\phi\bigl(\tanh(g_a+P_m(E_a)+c)\bigr),
    \label{eq:supp_fusion_score}
\end{equation}
where $q_\phi$ is a $128\to64\to1$ MLP with a SiLU activation and $c\in\mathbb R^{128}$ is a learned offset shared across patches and projections. In our implementation, $c$ is the output of a $2\to128\to128$ MLP with a SiLU activation at a fixed zero input. We add the learned bias $\beta_m$, which is initialized to zero, to each score and apply the softmax over the $M$ projections to obtain the weights $\alpha_a^{(m)}$ in Eq.~\eqref{eq:geometry_guided_weights}.

The output projection $P_o$ applies LayerNorm and a $128\to1024$ affine layer to the mixture $\sum_{m=1}^{M}\alpha_a^{(m)}P_m(E_a)$, and the direct residual $R_\phi$ applies a separate LayerNorm and a $96\to1024$ affine layer to $E_a$. Their sum is the residual $\Delta H_{\phi,a}$ in Eq.~\eqref{eq:geometry_guided_weights}, which is added to $H_a^{\mathrm p}$, while the special tokens stay unchanged as in Eq.~\eqref{eq:unified_conditioning}. We initialize the final affine layers of $P_o$ and $R_\phi$ to zero. Therefore, the residual is zero at initialization, and the fused history $\widetilde H$ starts from the original $H$.

\subsection{Single-Pass Forecasting at a Queried Horizon}
\label{sec:supp_forecasting}

The predictor $F_\theta$ in Sec.~\ref{sec:method_forecasting} receives the queried horizon $h$ in two places, the horizon embedding and the rotary position embedding. We detail both and the decoding below.

For the horizon embedding, we express $h$ in milliseconds, encode it with the 256-dimensional sinusoidal features of VGGT-World~\cite{sun2026vggtworld}, and map them with a $256\to256\to1024$ MLP with a SiLU activation. The horizon embedding is added to the pretrained noise-level embedding of $\sigma$, and the sum modulates every transformer block. We initialize the final affine layer of this MLP to zero. Therefore, the modulation at initialization uses only the pretrained noise-level embedding.

For the rotary position embedding, each token has one temporal and two spatial coordinates. Let $t_k$ be the end time of the $k$-th past packet, with $t_K=0$. A state at time $t$ has the temporal coordinate
\begin{equation}
    \tau(t)=\frac{t}{50\,\mathrm{ms}}+K-1,
    \label{eq:supp_rotary_time}
\end{equation}
where $50\,\mathrm{ms}$ is the time unit of the rotary coordinates. With $\Delta=50$\,ms, the $K$ past states lie at $0,\dots,K-1$, and the future state lies at $\tau(h)$, which can be fractional. Each patch token takes its zero-based row and column indices as spatial coordinates. The special tokens take zero for both spatial coordinates and share the temporal coordinate of their state.

At inference, we set $\sigma=1$ and predict $\hat Z_h=F_\theta(\epsilon,\widetilde H,h;1)$ from $\epsilon\sim\mathcal N(0,I)$ in a single forward pass, as in Eq.~\eqref{eq:single_pass_inference}. The frozen decoder $\mathcal D_g$ then takes the original geometric states followed by the predicted one, $[H;\hat Z_h]$. It resumes at the global-attention block paired with the fifth frame-attention block, which is where the geometric states are extracted. In the remaining blocks, frame attention operates within each state and global attention operates across the past and predicted states. The frozen heads read the depth and the camera pose at the future slot, and the point clouds in our evaluation are back-projected from this depth (Sec.~\ref{sec:supp_evaluation}). For multiple horizons from the same past events, $H$ and $\widetilde H$ are computed once, and the predictor and the decoder run once per horizon.

\subsection{Training with Targets from Future Events}
\label{sec:supp_training}

The training in Sec.~\ref{sec:method_training} takes its targets from future events. For each queried horizon $h$, we form the event image $I_h$ from the events in $(h-\Delta,h]$ and encode it together with $I_{1:K}$ using the frozen encoder $\Phi_g$, as in Eq.~\eqref{eq:teacher_future_state}. The target $Z_h^*$ is the geometric state at the future slot with stop-gradient, and it contains all patch and special tokens. The fused history $\widetilde H$ is computed separately from the past packets alone. The future events thus enter training only through the target $Z_h^*$ and the noisy state $X_\sigma$ built from it.

We implement the mixture $q_\sigma$ in Eq.~\eqref{eq:feature_prediction_loss} with two loss terms per queried horizon. The reconstruction term samples $\sigma$ from the base noise distribution $p_\sigma$ by drawing one of its 1,000 noise levels uniformly, and forms $X_\sigma=(1-\sigma)Z_h^*+\sigma\epsilon$ with $\epsilon\sim\mathcal N(0,I)$. The pure-noise term sets $\sigma=1$ and uses a separate noise sample $\epsilon_{\mathrm{pure}}\sim\mathcal N(0,I)$. They are computed as
\begin{equation}
    \begin{aligned}
        \mathcal L_{\mathrm{rec}}(h)
        &= \ell\bigl(F_\theta(X_\sigma,\widetilde H,h;\sigma),
                     Z_h^*\bigr), \\
        \mathcal L_{\mathrm{pure}}(h)
        &= \ell\bigl(F_\theta(\epsilon_{\mathrm{pure}},
                     \widetilde H,h;1), Z_h^*\bigr),
    \end{aligned}
    \label{eq:supp_training_losses}
\end{equation}
where $\ell$ is the mean squared error over all tokens. Within each update, $\epsilon_{\mathrm{pure}}$ is shared across the queried horizons, while the reconstruction noise is drawn separately for each horizon. We give the two terms equal weight and average them over the queried horizons, which gives the objective in Eq.~\eqref{eq:feature_prediction_loss} in expectation. The pure-noise term thus supervises exactly the prediction used at inference in Eq.~\eqref{eq:single_pass_inference}.

Both training stages use this objective. The first stage trains the predictor $F_\theta$, including its horizon embedding, jointly with the fusion. The second stage refines only the mixture in the fusion, which consists of the projections $P_m$, the scoring network $s_\phi$, the biases $\beta_m$, and the output projection $P_o$. The direct residual $R_\phi$ and the predictor stay fixed in this stage. Both encoders and the decoder remain frozen throughout training.

\section{Experimental Details}
\label{sec:supp_experiments}

\subsection{Training and Implementation Details}
\label{sec:supp_implementation}

\noindent\textbf{Pretrained checkpoints.}
The geometric encoder $\Phi_g$, the decoder $\mathcal D_g$, and the depth head use the public perception weights of EventVGGT~\cite{ren2026eventvggt}. For camera-pose forecasting, the same decoder is followed by the camera head of the official EventVGGT pose checkpoint. The temporal encoder $\Phi_e$ is the pretrained TESPEC~\cite{mohammadi2025tespec}, and we take the recurrent features of its first stage as the temporal features. The encoders, the decoder, and the heads are all frozen. The predictor is initialized from VGGT-World~\cite{sun2026vggtworld} (Sec.~\ref{sec:implementation}).

\noindent\textbf{Event representation.}
The event image $I_k$ accumulates the events of a packet into three channels. Each pixel shows the polarity of its most recent event, in red for positive and blue for negative, and the green channel is zero. The event tensor $V_k$ counts the events at each pixel in 10 temporal bins for each polarity, which gives 20 channels.

\begin{table}[t]
    \centering
    \caption{
        \textbf{Training configuration of EventWorld.}
        The learning rates are fixed, and the first stage uses $10^{-5}$ for the pretrained weights and $10^{-4}$ for the new ones.
    }
    \label{tab:supp_training}
    \footnotesize
    \setlength{\tabcolsep}{5pt}
    \renewcommand{\arraystretch}{1.1}
    \resizebox{\linewidth}{!}{%
    \begin{tabular}{lcc}
        \toprule
        Setting & First stage & Second stage \\
        \midrule
        Trained modules & Predictor and fusion & Mixture in the fusion \\
        Trained parameters & 432.95\,M + 478,084 & 378,564 \\
        Updates & 24,040 & 54,040 \\
        Learning rate & $10^{-5}$ / $10^{-4}$ & $3\times10^{-5}$ \\
        \midrule
        Optimizer & \multicolumn{2}{c}{AdamW, $(\beta_1,\beta_2)=(0.9,0.999)$} \\
        Weight decay & \multicolumn{2}{c}{0.05} \\
        Gradient clipping & \multicolumn{2}{c}{Norm of 1.0} \\
        Effective batch size & \multicolumn{2}{c}{One window} \\
        \bottomrule
    \end{tabular}%
    }
\end{table}

\noindent\textbf{Training schedule.}
As listed in Tab.~\ref{tab:supp_training}, the first stage trains the predictor, including its horizon embedding, together with the fusion, and the second stage refines only the mixture in the fusion. Each update samples one horizon from each of the ranges 100--300, 350--550, and 600--800\,ms on the 50\,ms grid and averages the three losses with equal weights. The optimizer is reset between the two stages. The forward passes of the predictor use bfloat16 autocast, while the parameters and the loss computation stay in float32. The 78,080 updates take about 55 hours on a single NVIDIA A100 GPU with 40\,GB of memory.

We evaluate the checkpoints on the validation set at the start of the second stage and every 13,510 updates thereafter. The validation metric is the AbsRel under the depth protocol of Sec.~\ref{sec:experimental_setup}, averaged within each recording and then across recordings and three horizons (200, 400, and 800\,ms). We select the earliest checkpoint with the lowest validation AbsRel, which is at update 40,530 of the second stage, and use it for all horizons and datasets.

\subsection{Dataset Splits and Evaluation Protocols}
\label{sec:supp_evaluation}

\noindent\textbf{Data splits.}
On EventScape~\cite{gehrig2021ramnet}, we train on 62, 59, and 59 recordings of \texttt{Town01}, \texttt{Town02}, and \texttt{Town03}, and hold out 7, 6, and 7 recordings of the same towns for validation, which give 200 validation windows. The 238 evaluation windows come from \texttt{Town05} in the official test archive, so the evaluation town is never seen in training. For depth forecasting on real data, we use \texttt{zurich\_city\_09\_b} from DSEC~\cite{gehrig2021dsec} and \texttt{sequence\_036} from PEOD~\cite{cui2026peod}. The camera-pose results in Tab.~\ref{table3} use \texttt{car\_urban\_day\_horse} from M3ED~\cite{chaney2023m3ed}. The qualitative camera-pose examples in Sec.~\ref{sec:supp_camera_pose} also use \texttt{car\_urban\_day\_penno\_small\_loop} for the parking windows, and \texttt{car\_urban\_night\_city\_hall} and \texttt{car\_urban\_night\_ucity\_small\_loop} at night.

\noindent\textbf{Real datasets.}
On DSEC, PEOD, and M3ED, EventWorld takes the same input as on EventScape, with three packets of 50\,ms at a resolution of $252\times504$. The windows are anchored at every second disparity timestamp on DSEC, every fourth eligible frame timestamp on PEOD, and every second pose timestamp on M3ED, and we keep the windows whose past events and future targets are fully covered by the recording. For the depth results in Fig.~\ref{fig7}, the evaluation mask on DSEC keeps the points with valid disparity within 30\,m that project into both camera views, and the mask on PEOD keeps all pixels with a finite and positive pseudo-depth from EventVGGT. The camera poses on M3ED are evaluated at the native timestamps of the pose annotations.

\noindent\textbf{Point-cloud evaluation.}
For each forecast, we align the predicted depth to the ground truth by the median scale and back-project both depth maps over the same valid non-sky pixels within 30\,m. The intrinsics are $f_x=f_y=256$, $c_x=252$, and $c_y=126$ at $252\times504$, which follow from the focal length reported for EventScape and the centered principal point of CARLA. All distances are normalized by the RMS radius of the reference point cloud about its centroid. Acc.\ is the mean distance from the predicted points to their nearest reference points, Comp.\ is the mean distance from the reference points to their nearest predicted points, and CD is the average of the two. $F_{1\%}$ is the harmonic mean of the precision and recall at a threshold of 1\% of the radius.

\noindent\textbf{Camera-pose evaluation.}
We evaluate the forecasts at 200, 400, 600, and 800\,ms. For ATE, we fit one Umeyama similarity transform per window that aligns the current and four future camera positions to the ground truth, and report the RMSE over these five positions. For RTE, we take the four predicted and ground-truth translations relative to the current pose, accounting for the calibrated camera extrinsics, and fit one nonnegative scale per window by least squares. For RRE, we measure the angular error between the predicted and ground-truth rotations from the current pose to each future pose in the calibrated event camera frame. In Tab.~\ref{table3}, RTE and RRE are averaged over the four horizons.

\subsection{Baselines, Ablation Variants, and Efficiency}
\label{sec:supp_baseline_details}

\noindent\textbf{Baselines.}
As listed in Tab.~\ref{tab:supp_baselines}, we fine-tune each baseline on EventScape for two epochs, separately on the RGB frames and on the three-channel event images. DINO-Foresight~\cite{karypidis2025dinofore} also updates its input embedding and mask token and decays its learning rate with a cosine schedule. VFMF~\cite{boduljak2026vfmf} starts from its public Cityscapes EMA checkpoint, and DriveLaW~\cite{xia2026drivelaw} adapts the attention projections of its video transformer with LoRA adapters of $r=\alpha=64$.

\begin{table}[t]
    \centering
    \caption{
        \textbf{Fine-tuning settings of the baselines.}
        Each baseline is fine-tuned on EventScape~\cite{gehrig2021ramnet} for two epochs, separately on the RGB frames and on the event images.
    }
    \label{tab:supp_baselines}
    \footnotesize
    \setlength{\tabcolsep}{5pt}
    \renewcommand{\arraystretch}{1.1}
    \resizebox{\linewidth}{!}{%
    \begin{tabular}{llccc}
        \toprule
        Method & Updated part & Optimizer & LR & Updates \\
        \midrule
        VGGT-World~\cite{sun2026vggtworld} & Predictor & AdamW & $10^{-5}$ & 3,712 \\
        DINO-Foresight~\cite{karypidis2025dinofore} & Masked transformer & Adam & $10^{-5}$ & 1,766 \\
        VFMF~\cite{boduljak2026vfmf} & Predictor & AdamW & $10^{-5}$ & 3,712 \\
        DriveLaW~\cite{xia2026drivelaw} & LoRA adapters & AdamW & $10^{-4}$ & 3,536 \\
        \bottomrule
    \end{tabular}%
    }
\end{table}

The baselines differ in how they reach a horizon and read out the depth. In Tab.~\ref{table1}, VGGT-World, DINO-Foresight, and VFMF forecast step by step in 200\,ms steps. DriveLaW generates one clip, from which we read the frame at the target time, with a frame interval of 40\,ms for RGB and 50\,ms for events, and VGGT~\cite{wang2025vggt} converts the generated frames into depth. DINO-Foresight and VFMF forecast DINOv2 features, which are recovered by inverse PCA and by the frozen VAE of VFMF, respectively. Both then apply their frozen DPT heads with 256 depth classes, and we convert the most likely class index $b$ into a relative depth of $1/\max(b,1)$ before the median-scale alignment.

\noindent\textbf{Ablation variants.}
For the number of past packets, we rebuild the geometric states and the targets for each $K$ and train a separate model with the same objective and two-stage schedule. For the temporal features, we remove them from the default model at inference without retraining, which measures how much the trained predictor relies on them. For the fusion, addition projects the normalized temporal features from 96 to 1024 channels and adds them to the patch tokens of the geometric states. Concatenation followed by an MLP concatenates the normalized features of the two encoders along the channel dimension and applies a $1120\to128\to1024$ MLP with a SiLU activation, whose output is added to the patch tokens as a residual. For the step-by-step rollout, we train the predictor with targets 50\,ms ahead. Starting from the fused history, each step then appends the latest prediction and drops the oldest state, and each queried state is decoded jointly with the original geometric states $H$.

\noindent\textbf{Efficiency measurement.}
The core compute in Fig.~\ref{fig9} covers the online feature encoding, conditioning, future prediction, and depth readout. We measure the wall-clock latency with CUDA synchronization on a single NVIDIA A100 GPU with 40\,GB of memory, from the observations in host memory to the target depth returned to the CPU.

\section{Additional Results}
\label{sec:supp_results}

\begin{figure*}[t]
    \centering
    \includegraphics[width=0.85\linewidth]{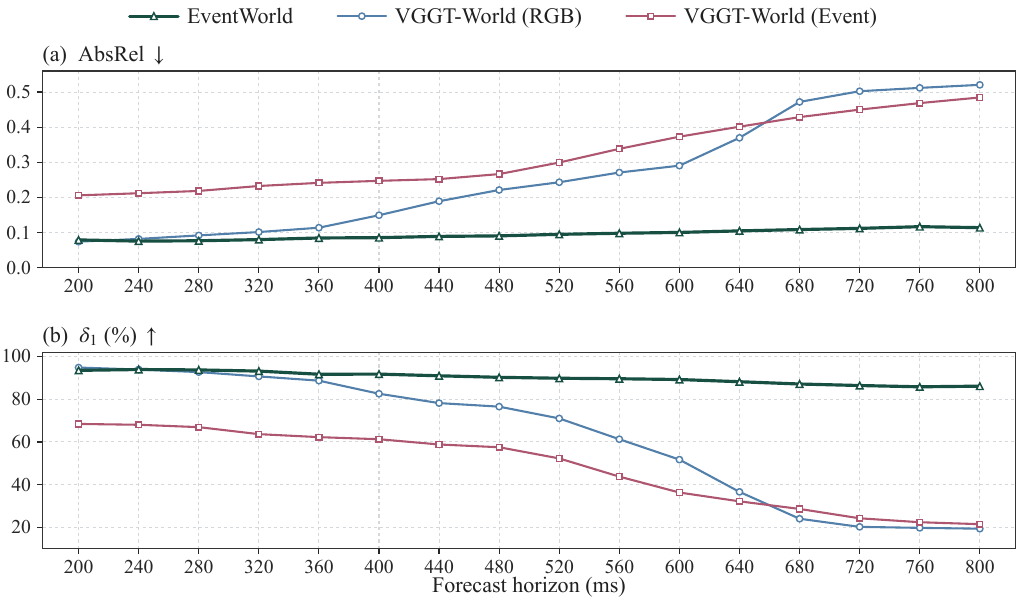}
    \caption{
        \textbf{Depth forecasting across horizons on EventScape~\cite{gehrig2021ramnet}.}
        (a) AbsRel and (b) $\delta_1$ at 16 horizons from 200 to 800\,ms.
        Both VGGT-World~\cite{sun2026vggtworld} variants use 40\,ms steps.
        EventWorld degrades gradually, including at the 12 horizons never sampled in training.
    }
    \label{fig:supp_depth_curve}
\end{figure*}

\begin{figure*}[t]
    \centering
    \includegraphics[width=0.9\textwidth]{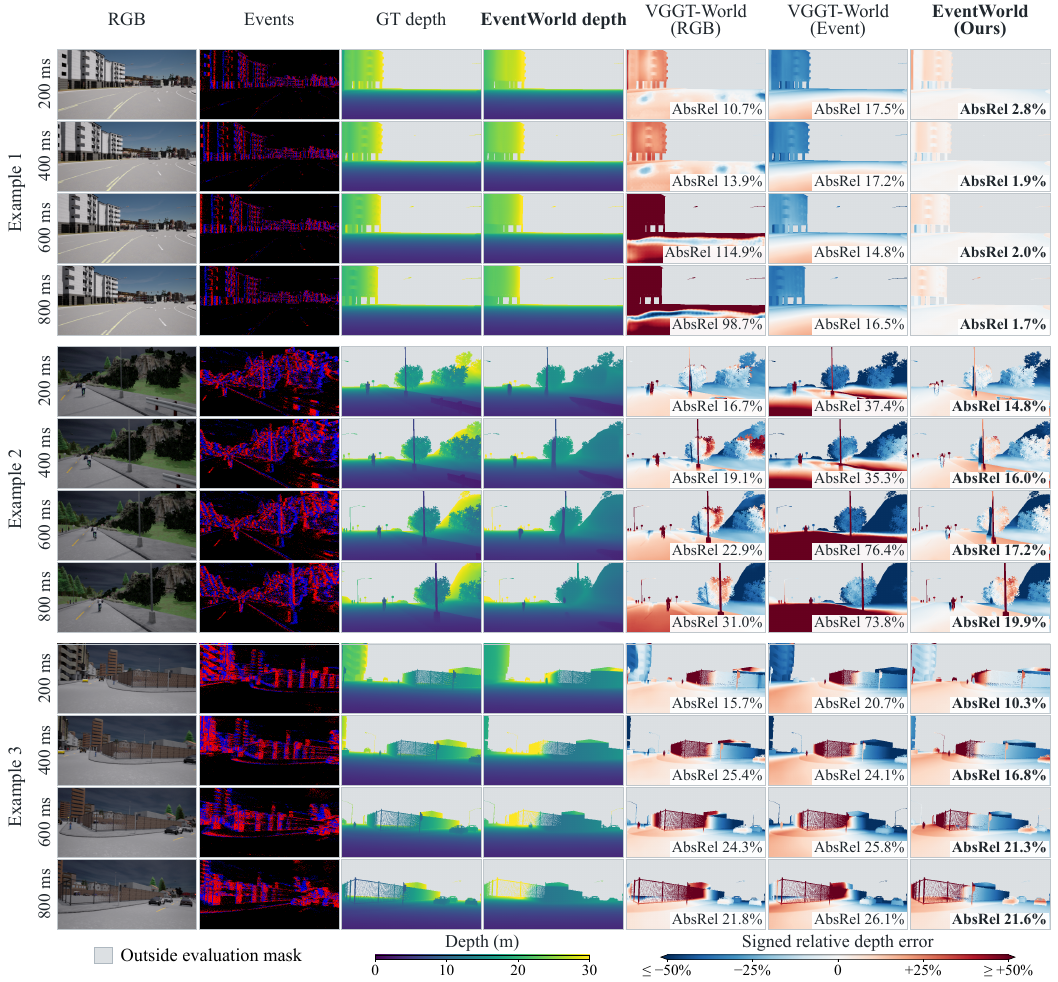}
    \caption{
        \textbf{Qualitative depth forecasting on EventScape~\cite{gehrig2021ramnet}.}
        Three examples at four horizons, showing the RGB frame and events at the target time, the ground-truth and forecast depth, and the signed relative depth error of each method.
        Blue and red mean underestimated and overestimated depth, and gray pixels are outside the evaluation mask.
        EventWorld gives the lowest AbsRel in all 12 cases.
    }
    \label{fig:supp_depth_qualitative}
\end{figure*}

The main paper reports each task at selected horizons. Since a forecast should stay accurate far ahead, we complete these results across horizons in this section.

\begin{table*}[t]
\centering
\caption{
    \textbf{Future point-cloud forecasting at 400 and 600\,ms on EventScape~\cite{gehrig2021ramnet}.}
    The metrics follow Tab.~\ref{table2} of the main paper, and \emph{Mean} averages the two horizons.
    EventWorld achieves the best Acc., CD, and $F_{1\%}$ among all methods at both horizons.
    \textbf{Bold} and \underline{underlined} values mark the best and second-best results, respectively.
}
\label{tab:supp_pointcloud}
\begingroup
\fontsize{9}{10.5}\selectfont
\setlength{\tabcolsep}{3pt}
\renewcommand{\arraystretch}{1.16}
\resizebox{\linewidth}{!}{%
\begin{tabular}{@{}cc*{3}{cccc}@{}}
\toprule
\multirow{2}{*}{Method} & \multirow{2}{*}{Input} & \multicolumn{4}{c}{400\,ms} & \multicolumn{4}{c}{600\,ms} & \multicolumn{4}{c}{Mean} \\
\cmidrule(lr){3-6}\cmidrule(lr){7-10}\cmidrule(lr){11-14}
& & Acc.$\downarrow$ & Comp.$\downarrow$ & CD$\downarrow$ & $F_{1\%}\uparrow$ & Acc.$\downarrow$ & Comp.$\downarrow$ & CD$\downarrow$ & $F_{1\%}\uparrow$ & Acc.$\downarrow$ & Comp.$\downarrow$ & CD$\downarrow$ & $F_{1\%}\uparrow$ \\
\midrule
Copy-last & Event & 0.0917 & 0.0657 & 0.0787 & 30.79 & 0.1052 & 0.0731 & 0.0891 & 29.85 & 0.0984 & 0.0694 & 0.0839 & 30.32 \\
\midrule
DINO-Foresight~\cite{karypidis2025dinofore} & \multirow{4}{*}{RGB} & 0.2995 & 0.0645 & 0.1820 & 28.81 & 0.3716 & 0.0676 & 0.2196 & 26.03 & 0.3356 & 0.0660 & 0.2008 & 27.42 \\
VFMF~\cite{boduljak2026vfmf} &  & 0.1605 & 0.0677 & 0.1141 & 15.58 & 0.2173 & 0.0755 & 0.1464 & 13.11 & 0.1889 & 0.0716 & 0.1302 & 14.35 \\
VGGT-World~\cite{sun2026vggtworld} &  & 0.0751 & \textbf{0.0421} & 0.0586 & \underline{37.78} & 0.1257 & 0.0595 & 0.0926 & 27.18 & 0.1004 & 0.0508 & 0.0756 & 32.48 \\
DriveLaW~\cite{xia2026drivelaw} &  & \underline{0.0710} & \underline{0.0422} & \underline{0.0566} & 37.73 & 0.0788 & \textbf{0.0478} & \underline{0.0633} & \underline{33.72} & \underline{0.0749} & \textbf{0.0450} & \underline{0.0599} & \underline{35.73} \\
\midrule
DINO-Foresight~\cite{karypidis2025dinofore} & \multirow{5}{*}{Event} & 0.2942 & 0.1837 & 0.2389 & 2.17 & 0.3043 & 0.1746 & 0.2395 & 2.29 & 0.2992 & 0.1791 & 0.2392 & 2.23 \\
VFMF~\cite{boduljak2026vfmf} &  & 0.2694 & 0.0767 & 0.1731 & 16.74 & 0.2665 & 0.0800 & 0.1733 & 16.26 & 0.2680 & 0.0784 & 0.1732 & 16.50 \\
DriveLaW~\cite{xia2026drivelaw} &  & 0.1210 & 0.1533 & 0.1371 & 15.00 & 0.0906 & 0.1329 & 0.1118 & 19.74 & 0.1058 & 0.1431 & 0.1244 & 17.37 \\
VGGT-World~\cite{sun2026vggtworld} &  & 0.0732 & 0.1350 & 0.1041 & 20.01 & \underline{0.0785} & 0.1426 & 0.1105 & 18.45 & 0.0759 & 0.1388 & 0.1073 & 19.23 \\
\addlinespace[2pt]
\textbf{EventWorld (Ours)} &  & \textbf{0.0512} & 0.0451 & \textbf{0.0481} & \textbf{45.51} & \textbf{0.0565} & \underline{0.0510} & \textbf{0.0537} & \textbf{44.35} & \textbf{0.0538} & \underline{0.0481} & \textbf{0.0509} & \textbf{44.93} \\
\bottomrule
\end{tabular}}
\endgroup
\end{table*}

\begin{figure*}[t]
    \centering
    \includegraphics[width=0.9\textwidth]{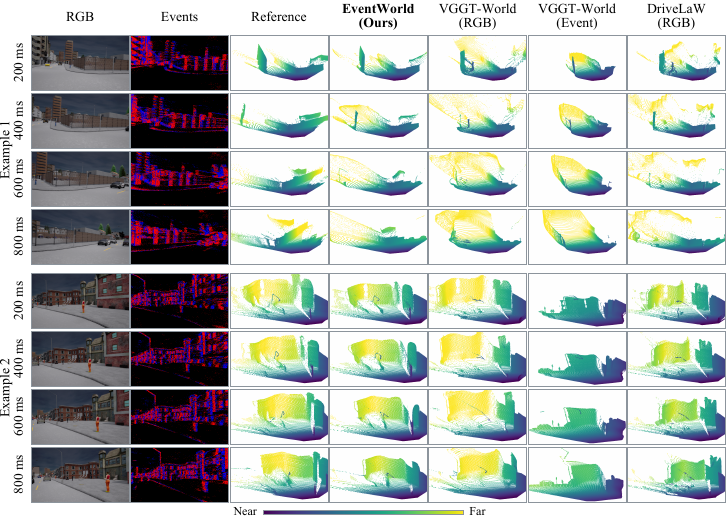}
    \caption{
        \textbf{Qualitative point-cloud forecasting on EventScape~\cite{gehrig2021ramnet}.}
        Two examples at 200, 400, 600, and 800\,ms, colored from near to far.
        The RGB frames and events are shown for reference, and the reference point clouds are back-projected from the ground-truth depth at the target time.
        EventWorld preserves the scene layout up to 800\,ms.
    }
    \label{fig:supp_pointcloud_qualitative}
\end{figure*}

\begin{figure*}[!t]
    \centering
    \includegraphics[width=0.85\linewidth]{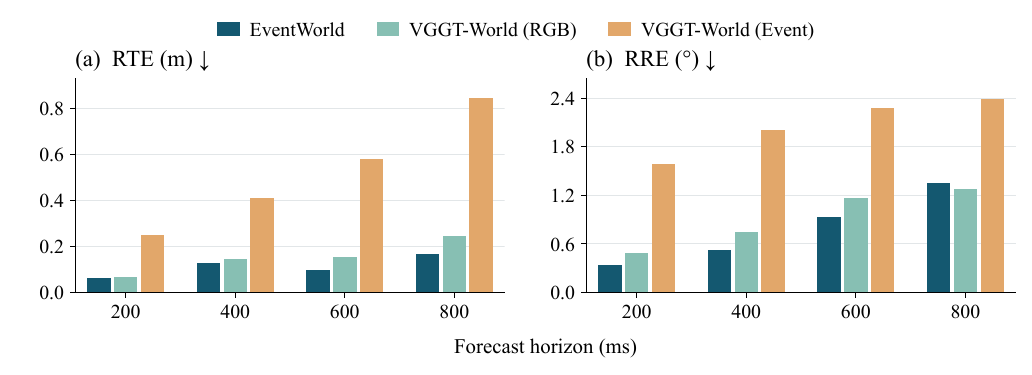}
    \caption{
        \textbf{Camera-pose errors at each horizon on M3ED~\cite{chaney2023m3ed}.}
        (a) RTE and (b) RRE of EventWorld and both VGGT-World~\cite{sun2026vggtworld} variants at 200, 400, 600, and 800\,ms.
        EventWorld has the lowest RTE at every horizon and the lowest RRE up to 600\,ms.
    }
    \label{fig:supp_camera_errors}
\end{figure*}

\begin{figure*}[p]
    \centering
    \includegraphics[width=\textwidth,height=0.88\textheight,keepaspectratio]{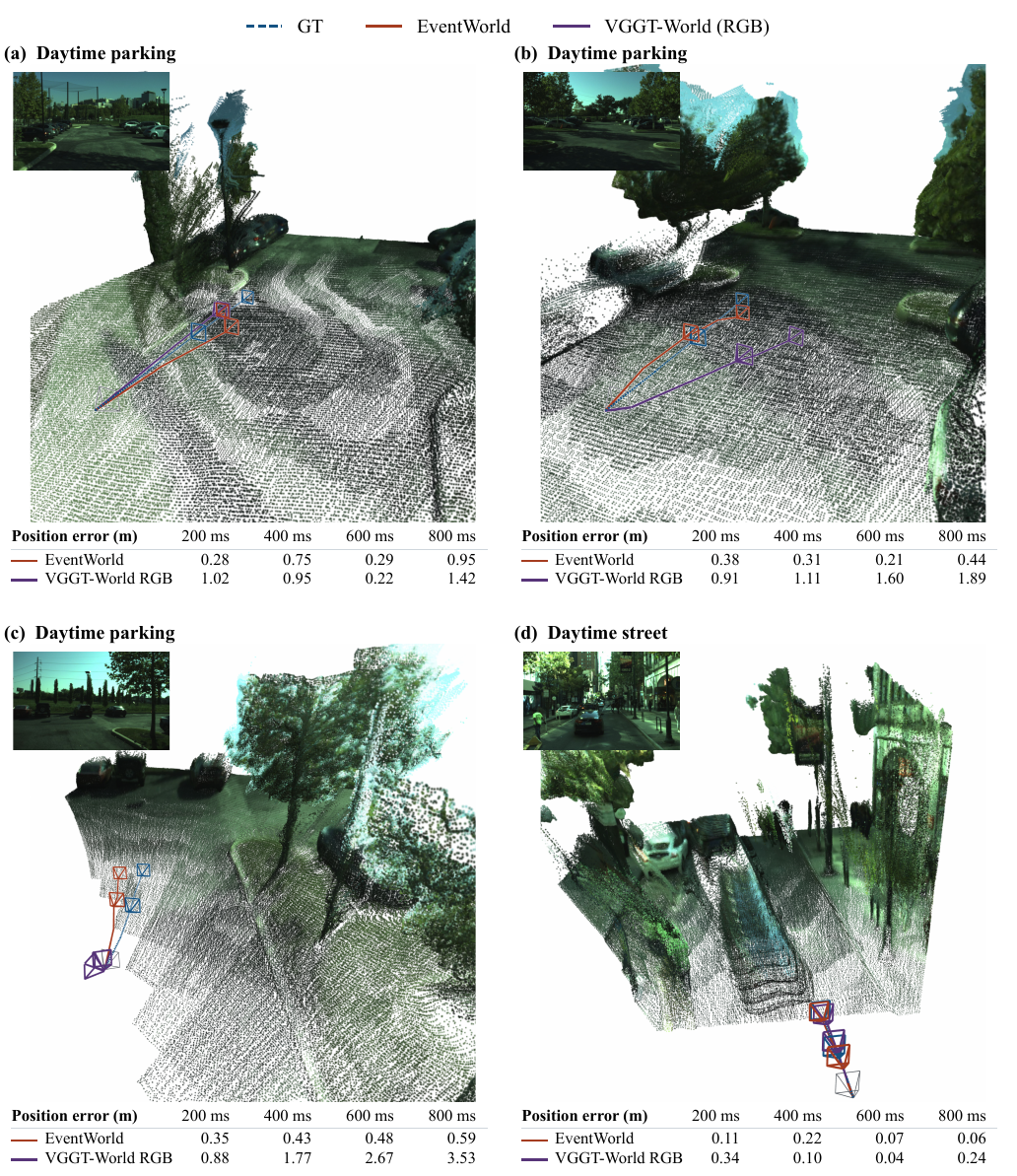}
    \caption{
        \textbf{Zero-shot camera-pose forecasting in daytime scenes of M3ED~\cite{chaney2023m3ed}.}
        Three parking windows (a--c) and one street window (d).
        Each inset shows the RGB frame at the observation time, and the 3D background is reconstructed from the recorded RGB frames and ground-truth poses only for visualization.
        Each table lists the distance between the forecast and ground-truth camera positions for EventWorld and the RGB-based VGGT-World~\cite{sun2026vggtworld}, after fitting one translation scale per method and window over the four horizons.
        EventWorld has the lower error in 13 of the 16 cases.
    }
    \label{fig:supp_camera_qualitative}
\end{figure*}

\begin{figure*}[p]
    \centering
    \includegraphics[width=\textwidth,height=0.88\textheight,keepaspectratio]{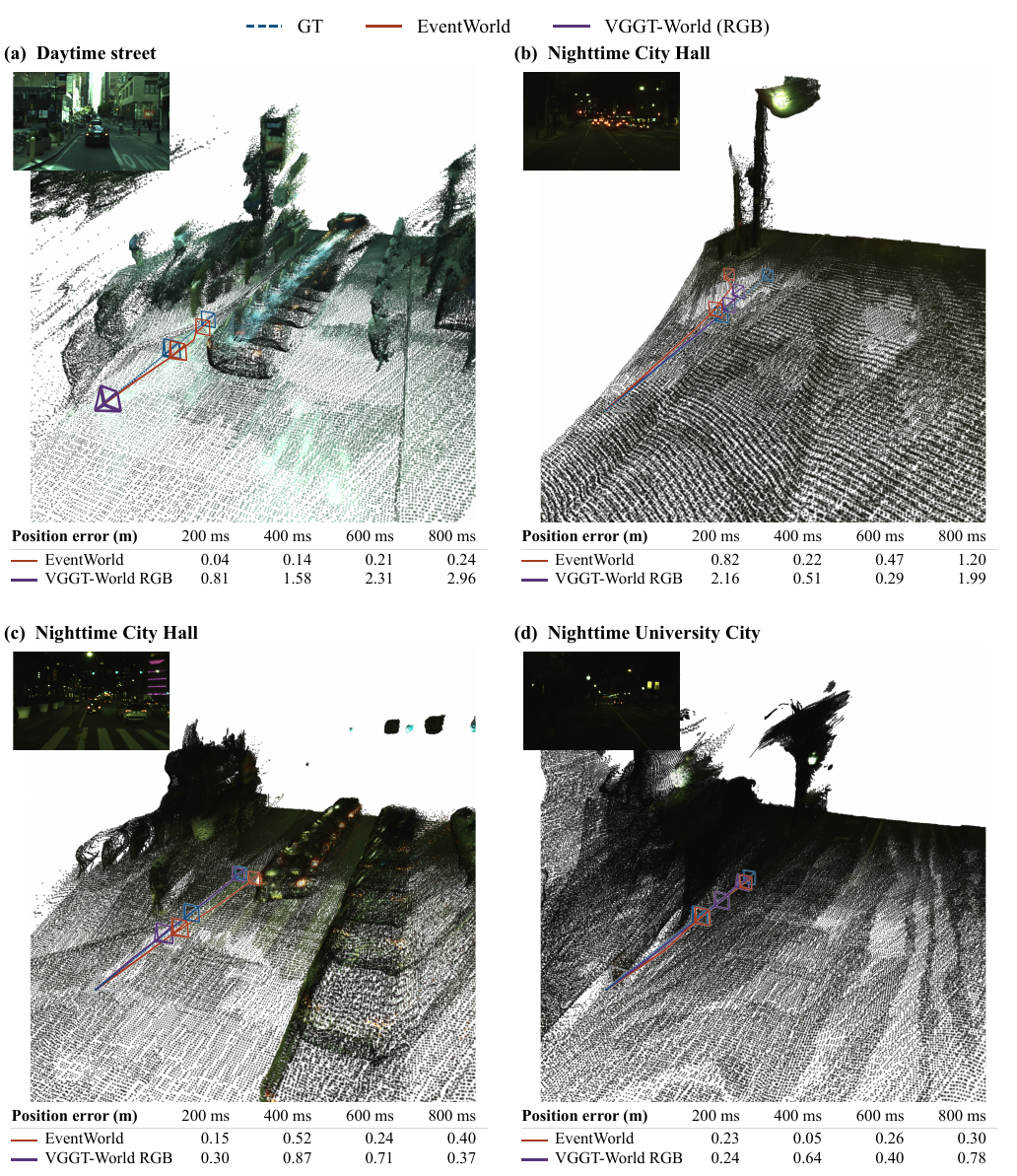}
    \caption{
        \textbf{Zero-shot camera-pose forecasting on urban roads of M3ED~\cite{chaney2023m3ed}.}
        One daytime window (a) and three nighttime windows (b--d), shown as in Fig.~\ref{fig:supp_camera_qualitative}.
        The fitted translation scale of the RGB-based VGGT-World is zero in (a).
        EventWorld has the lower error in 14 of the 16 cases.
    }
    \label{fig:supp_camera_urban}
\end{figure*}

\begin{figure*}[t]
    \centering
    \includegraphics[width=0.8\linewidth]{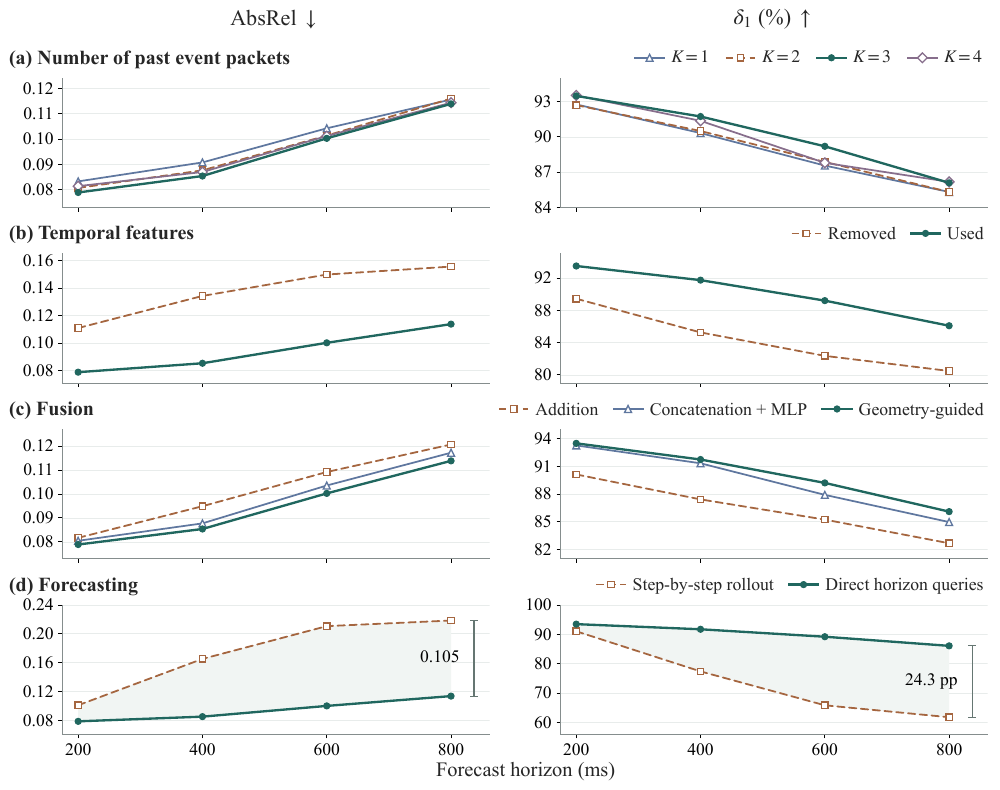}
    \caption{
        \textbf{Ablation results across horizons on EventScape~\cite{gehrig2021ramnet}.}
        AbsRel and $\delta_1$ at 200, 400, 600, and 800\,ms for (a) the number of past event packets, (b) the temporal features, (c) the fusion, and (d) the forecasting.
        The conclusions of Tab.~\ref{table4} of the main paper also hold at 400 and 600\,ms, and the gain of direct prediction grows with the horizon.
    }
    \label{fig:supp_ablation}
\end{figure*}

\subsection{Future Depth Forecasting}
\label{sec:supp_depth}

In Tab.~\ref{table1}, depth forecasting is evaluated at four horizons. Here, we evaluate it at 16 horizons from 200 to 800\,ms at 40\,ms intervals, which is the interval of the depth annotations on EventScape, with the same model and evaluation windows as in Tab.~\ref{table1}. Since the training horizons lie on a 50\,ms grid, 12 of these 16 horizons are never sampled in training. As shown in Fig.~\ref{fig:supp_depth_curve}, the accuracy of EventWorld still changes gradually over all horizons, including the unseen ones, and its $\delta_1$ remains above 85\% at 800\,ms. This shows that the horizon embedding accepts continuous values of $h$, as stated in Sec.~\ref{sec:method_forecasting}.

The figure also includes both VGGT-World~\cite{sun2026vggtworld} variants, which forecast step by step. They use 200\,ms steps in Tab.~\ref{table1}, whereas reaching the horizons here requires 40\,ms steps, so a horizon of 800\,ms takes 20 steps instead of 4. Their numbers at the four shared horizons therefore differ from Tab.~\ref{table1}. The RGB-based VGGT-World is comparable to EventWorld at short horizons, whereas both variants degrade much faster as the horizon increases and reach a $\delta_1$ of about 20\% at 800\,ms. This steeper degradation is consistent with the accumulation of errors over the rollout, which EventWorld avoids by predicting each horizon directly from the past events.

As shown in Fig.~\ref{fig:supp_depth_qualitative}, we provide three more examples at four horizons. EventWorld gives the lowest AbsRel among the three methods in all 12 cases. In Example~1, it preserves the building facade and the road layout up to 800\,ms, where the error of the RGB-based VGGT-World grows sharply. In Example~2, it reduces the depth errors on the road. Example~3 is a harder case. The errors along the roadside fence remain at longer horizons, and the AbsRel of EventWorld at 800\,ms (21.6\%) is close to that of the RGB-based VGGT-World (21.8\%).

\subsection{Future Point-Cloud Forecasting}
\label{sec:supp_pointcloud}

In Tab.~\ref{table2}, point-cloud forecasting is evaluated at 200 and 800\,ms. We report the two intermediate horizons in Tab.~\ref{tab:supp_pointcloud} under the same protocol. EventWorld achieves the best accuracy, CD, and F-score among all methods at both horizons. Compared with DriveLaW, the best RGB-based method, it reduces the average CD by 15.0\% and raises the average F-score from 35.73\% to 44.93\%. Together with Tab.~\ref{table2}, the four horizons also show that EventWorld degrades more slowly. From 200 to 800\,ms, its F-score drops by only 3.8 percentage points (46.54\% to 42.75\%), whereas that of DriveLaW drops by 12.3 (46.70\% to 34.41\%).

As shown in Fig.~\ref{fig:supp_pointcloud_qualitative}, we extend Fig.~\ref{fig5} to two examples at four horizons and add the RGB-based DriveLaW. In Example~1, EventWorld preserves the road layout up to 800\,ms, whereas both VGGT-World variants distort the roadside geometry at longer horizons. In Example~2, EventWorld keeps the distant building surfaces at all four horizons, as the RGB-based DriveLaW does, whereas the event-adapted VGGT-World largely misses them.

\subsection{Future Camera-Pose Forecasting}
\label{sec:supp_camera_pose}

In Tab.~\ref{table3}, camera-pose forecasting is evaluated on M3ED with the model trained on EventScape, without fine-tuning. As shown in Fig.~\ref{fig:supp_camera_errors}, we further report the RTE and RRE at each horizon for EventWorld and both VGGT-World variants. EventWorld has the lowest RTE at all four horizons, and its margin over the RGB-based VGGT-World is larger at 600 and 800\,ms. For RRE, EventWorld is the lowest up to 600\,ms, while the RGB-based VGGT-World is slightly lower at 800\,ms. The event-adapted VGGT-World has the highest RTE and RRE at all four horizons.

As shown in Figs.~\ref{fig:supp_camera_qualitative} and~\ref{fig:supp_camera_urban}, we also extend Fig.~\ref{fig6} to eight windows from four recordings of M3ED, which cover daytime parking, daytime streets, and nighttime roads (Sec.~\ref{sec:supp_evaluation}). EventWorld has a lower position error than the RGB-based VGGT-World in 27 of the 32 cases shown. In the parking window (c), the RGB-based forecast stays near the starting position and misses the forward motion, so its error reaches 3.53\,m at 800\,ms, while that of EventWorld is 0.59\,m. The nighttime windows are mixed. At 800\,ms, EventWorld reduces the error from 0.78 to 0.30\,m in the University City window, whereas the two methods are close in the second City Hall window, with 0.40\,m for EventWorld and 0.37\,m for the RGB-based VGGT-World.

\subsection{Ablation Study}
\label{sec:supp_ablation}

In Tab.~\ref{table4}, the ablations are evaluated at 200 and 800\,ms. As shown in Fig.~\ref{fig:supp_ablation}, the same conclusions hold at 400 and 600\,ms. Three past packets give the lowest AbsRel at all four horizons, and the differences among the numbers of packets become small at 800\,ms. The temporal features improve both metrics at every horizon. The geometry-guided fusion also outperforms addition and concatenation followed by an MLP on both metrics at 400 and 600\,ms. Finally, the gain of direct prediction over the step-by-step rollout grows with the horizon. Its gain in $\delta_1$ rises from 2.4 percentage points at 200\,ms to 24.3 at 800\,ms, where it also reduces the AbsRel from 0.2185 to 0.1139. This again reflects that errors accumulate when the future is rolled out step by step.

%% file: main.bib
@inproceedings{hu2023uniad,
 title={Planning-oriented autonomous driving},
  author={Hu, Yihan and Yang, Jiazhi and Chen, Li and Li, Keyu and Sima, Chonghao and Zhu, Xizhou and Chai, Siqi and Du, Senyao and Lin, Tianwei and Wang, Wenhai and others},
  booktitle={2023 IEEE/CVF Conference on Computer Vision and Pattern Recognition (CVPR)},
  pages={17853--17862},
  year={2023},
  organization={IEEE}
}

@article{hu2022mile,
  title={Model-based imitation learning for urban driving},
  author={Hu, Anthony and Corrado, Gianluca and Griffiths, Nicolas and Murez, Zachary and Gurau, Corina and Yeo, Hudson and Kendall, Alex and Cipolla, Roberto and Shotton, Jamie},
  journal={Advances in Neural Information Processing Systems},
  volume={35},
  pages={20703--20716},
  year={2022}
}

@inproceedings{hu2021fiery,
   title={Fiery: Future instance prediction in bird{\textquoteright}s-eye view from surround monocular cameras},
  author={Hu, Anthony and Murez, Zak and Mohan, Nikhil and Dudas, Sof{\'\i}a and Hawke, Jeffrey and Badrinarayanan, Vijay and Cipolla, Roberto and Kendall, Alex},
  booktitle={2021 IEEE/CVF International Conference on Computer Vision (ICCV)},
  pages={15253--15262},
  year={2021},
  organization={IEEE}
}

@inproceedings{wang2024drivedreamer,
   title={Drivedreamer: Towards real-world-drive world models for autonomous driving},
  author={Wang, Xiaofeng and Zhu, Zheng and Huang, Guan and Chen, Xinze and Zhu, Jiagang and Lu, Jiwen},
  booktitle={European conference on computer vision},
  pages={55--72},
  year={2024},
  organization={Springer}
}

@inproceedings{min2024driveworld,
   title={Driveworld: 4d pre-trained scene understanding via world models for autonomous driving},
  author={Min, Chen and Zhao, Dawei and Xiao, Liang and Zhao, Jian and Xu, Xinli and Zhu, Zheng and Jin, Lei and Li, Jianshu and Guo, Yulan and Xing, Junliang and others},
  booktitle={2024 IEEE/CVF Conference on Computer Vision and Pattern Recognition (CVPR)},
  pages={15522--15533},
  year={2024},
  organization={IEEE}
}

@inproceedings{karypidis2025dinofore,
  title = {{DINO-Foresight: Looking into the Future with DINO}},
  author = {Karypidis, Efstathios and Kakogeorgiou, Ioannis and Gidaris, Spyridon and Komodakis, Nikos},
  booktitle = {Advances in Neural Information Processing Systems},
  volume = {38},
  year = {2025},
  pages = {181689--181721},
  doi = {10.52202/085713-5466},
  url = {https://doi.org/10.52202/085713-5466}
}

@inproceedings{wang2025vggt,
   title={Vggt: Visual geometry grounded transformer},
  author={Wang, Jianyuan and Chen, Minghao and Karaev, Nikita and Vedaldi, Andrea and Rupprecht, Christian and Novotny, David},
  booktitle={2025 IEEE/CVF Conference on Computer Vision and Pattern Recognition (CVPR)},
  pages={5294--5306},
  year={2025},
  organization={IEEE}
}

@inproceedings{sun2026vggtworld,
  title={Vggt-world: Transforming vggt into an autoregressive geometry world model},
  author={Sun, Xiangyu and Wang, Shijie and Zhang, Fengyi and Liu, Lin and Jia, Caiyan and Song, Ziying and Huang, Zi and Luo, Yadan},
  booktitle={European Conference on Computer Vision},
  pages={382--400},
  year={2026},
  organization={Springer}
}

@article{gehrig2021dsec,
  title={Dsec: A stereo event camera dataset for driving scenarios},
  author={Gehrig, Mathias and Aarents, Willem and Gehrig, Daniel and Scaramuzza, Davide},
  journal={IEEE Robotics and Automation Letters},
  volume={6},
  number={3},
  pages={4947--4954},
  year={2021},
  publisher={IEEE}
}

@article{gallego2019survey,
  title={Event-based vision: A survey},
  author={Gallego, Guillermo and Delbr{\"u}ck, Tobi and Orchard, Garrick and Bartolozzi, Chiara and Taba, Brian and Censi, Andrea and Leutenegger, Stefan and Davison, Andrew J and Conradt, J{\"o}rg and Daniilidis, Kostas and others},
  journal={IEEE transactions on pattern analysis and machine intelligence},
  volume={44},
  number={1},
  pages={154--180},
  year={2020},
  publisher={IEEE}
}

@article{gehrig2024lowlatency,
   title={Low-latency automotive vision with event cameras},
  author={Gehrig, Daniel and Scaramuzza, Davide},
  journal={Nature},
  volume={629},
  number={8014},
  pages={1034--1040},
  year={2024},
  publisher={Nature Publishing Group UK, London}
}

@inproceedings{liu2026unidynamics,
  title={UniDynamics: Event-RGB Fusion for Unified Future 4D Dynamic Scene Generation},
  author={Liu, Daikun and Zhan, Xin and Wang, Teng and Wang, Xiaoping and Sun, Changyin},
  booktitle={European Conference on Computer Vision},
  pages={202--220},
  year={2026},
  organization={Springer}
}

@inproceedings{bartolomei2025depthanyevent,
  title={Depth anyevent: A cross-modal distillation paradigm for event-based monocular depth estimation},
  author={Bartolomei, Luca and Mannocci, Enrico and Tosi, Fabio and Poggi, Matteo and Mattoccia, Stefano},
  booktitle={2025 IEEE/CVF International Conference on Computer Vision (ICCV)},
  pages={19669--19678},
  year={2025},
  organization={IEEE}
}

@inproceedings{ren2026eventvggt,
 title={Eventvggt: Exploring cross-modal distillation for consistent event-based depth estimation},
  author={Ren, Yinrui and Zhu, Jinjing and Chen, Kanghao and Li, Zhuoxiao and Ou, Jing and Cao, Zidong and Hua, Tongyan and Shi, Peilun and Fu, Yingchun and Zhao, Wufan and others},
  booktitle={European Conference on Computer Vision},
  pages={430--448},
  year={2026},
  organization={Springer}
}

@inproceedings{gehrig2023rvt,
  title={Recurrent vision transformers for object detection with event cameras},
  author={Gehrig, Mathias and Scaramuzza, Davide},
  booktitle={2023 IEEE/CVF Conference on Computer Vision and Pattern Recognition (CVPR)},
  pages={13884--13893},
  year={2023},
  organization={IEEE}
}

@inproceedings{mohammadi2025tespec,
title={Tespec: Temporally-enhanced self-supervised pretraining for event cameras},
  author={Mohammadi, Mohammad and Wu, Ziyi and Gilitschenski, Igor},
  booktitle={2025 IEEE/CVF International Conference on Computer Vision (ICCV)},
  pages={7782--7793},
  year={2025},
  organization={IEEE}
}

@article{lipman2022flowmatching,
 title={Flow matching for generative modeling},
  author={Lipman, Yaron and Chen, Ricky TQ and Ben-Hamu, Heli and Nickel, Maximilian and Le, Matt},
  journal={arXiv preprint arXiv:2210.02747},
  year={2022}
}

@inproceedings{yang2024genad,
  title={Generalized predictive model for autonomous driving},
  author={Yang, Jiazhi and Gao, Shenyuan and Qiu, Yihang and Chen, Li and Li, Tianyu and Dai, Bo and Chitta, Kashyap and Wu, Penghao and Zeng, Jia and Luo, Ping and others},
  booktitle={2024 IEEE/CVF Conference on Computer Vision and Pattern Recognition (CVPR)},
  pages={14662--14672},
  year={2024},
  organization={IEEE}
}

@article{gao2024vista,
  title={Vista: A generalizable driving world model with high fidelity and versatile controllability},
  author={Gao, Shenyuan and Yang, Jiazhi and Chen, Li and Chitta, Kashyap and Qiu, Yihang and Geiger, Andreas and Zhang, Jun and Li, Hongyang},
  journal={Advances in Neural Information Processing Systems},
  volume={37},
  pages={91560--91596},
  year={2024}
}

@inproceedings{ni2025maskgwm,
 title={Maskgwm: A generalizable driving world model with video mask reconstruction},
  author={Ni, Jingcheng and Guo, Yuxin and Liu, Yichen and Chen, Rui and Lu, Lewei and Wu, Zehuan},
  booktitle={2025 IEEE/CVF Conference on Computer Vision and Pattern Recognition (CVPR)},
  pages={22381--22391},
  year={2025},
  organization={IEEE}
}

@inproceedings{karypidis2025futurist,
 title={Advancing semantic future prediction through multimodal visual sequence transformers},
  author={Karypidis, Efstathios and Kakogeorgiou, Ioannis and Gidaris, Spyros and Komodakis, Nikos},
  booktitle={2025 IEEE/CVF Conference on Computer Vision and Pattern Recognition (CVPR)},
  pages={3793--3803},
  year={2025},
  organization={IEEE}
}

@inproceedings{hidalgo2020e2depth,
  title={Learning monocular dense depth from events},
  author={Hidalgo-Carri{\'o}, Javier and Gehrig, Daniel and Scaramuzza, Davide},
  booktitle={2020 International Conference on 3D Vision (3DV)},
  pages={534--542},
  year={2020},
  organization={IEEE}
}

@inproceedings{rudnev2023eventnerf,
 title={Eventnerf: Neural radiance fields from a single colour event camera},
  author={Rudnev, Viktor and Elgharib, Mohamed and Theobalt, Christian and Golyanik, Vladislav},
  booktitle={2023 IEEE/CVF Conference on Computer Vision and Pattern Recognition (CVPR)},
  pages={4992--5002},
  year={2023},
  organization={IEEE}
}

@article{wang2024evggs,
  title={Evggs: A collaborative learning framework for event-based generalizable gaussian splatting},
  author={Wang, Jiaxu and He, Junhao and Zhang, Ziyi and Sun, Mingyuan and Sun, Jingkai and Xu, Renjing},
  journal={arXiv preprint arXiv:2405.14959},
  year={2024}
}

@article{wu2024emotion,
  title={E-motion: Future motion simulation via event sequence diffusion},
  author={Wu, Song and Zhu, Zhiyu and Hou, Junhui and Shi, Guangming and Wu, Jinjian},
  journal={Advances in Neural Information Processing Systems},
  volume={37},
  pages={105552--105582},
  year={2024}
}

@article{das2026f3,
  title={Fast Feature Field (F3): A general predictive representation of events for robot perception},
  author={Das, Richeek and Daniilidis, Kostas and Chaudhari, Pratik},
  journal={Science Robotics},
  volume={11},
  number={119},
  pages={eaec8218},
  year={2026},
  publisher={American Association for the Advancement of Science}
}

@inproceedings{zheng2024occworld,
  title={Occworld: Learning a 3d occupancy world model for autonomous driving},
  author={Zheng, Wenzhao and Chen, Weiliang and Huang, Yuanhui and Zhang, Borui and Duan, Yueqi and Lu, Jiwen},
  booktitle={European conference on computer vision},
  pages={55--72},
  year={2024},
  organization={Springer}
}

@article{zhou2025dinowm,
    title={Dino-wm: World models on pre-trained visual features enable zero-shot planning},
  author={Zhou, Gaoyue and Pan, Hengkai and LeCun, Yann and Pinto, Lerrel},
  journal={arXiv preprint arXiv:2411.04983},
  year={2024}
}

@inproceedings{zubic2024ssm,
  title={State space models for event cameras},
  author={Zubic, Nikola and Gehrig, Mathias and Scaramuzza, Davide},
  booktitle={Proceedings of the IEEE/CVF conference on computer vision and pattern recognition},
  pages={5819--5828},
  year={2024}
}

@article{chen2026scaleevent,
  title={Scaling Dense Event-Stream Pretraining from Visual Foundation Models},
  author={Chen, Zhiwen and Hou, Junhui and Zhu, Zhiyu and Wu, Jinjian and Shi, Guangming},
  journal={arXiv preprint arXiv:2603.03969},
  year={2026}
}

@inproceedings{zhu2025eventdam,
  title={Depth any event stream: Enhancing event-based monocular depth estimation via dense-to-sparse distillation},
  author={Zhu, Jinjing and Pan, Tianbo and Cao, Zidong and Liu, Yexin and Kwok, James T and Xiong, Hui},
  booktitle={2025 IEEE/CVF International Conference on Computer Vision (ICCV)},
  pages={5146--5155},
  year={2025},
  organization={IEEE}
}

@article{kim2026e2egs,
  title={E2EGS: Event-to-Edge Gaussian Splatting for Pose-Free 3D Reconstruction},
  author={Kim, Yunsoo and Sung, Changki and Hong, Dasol and Myung, Hyun},
  journal={arXiv preprint arXiv:2603.14684},
  year={2026}
}

@inproceedings{liang2025stp,
  title={Efficient event camera data pretraining with adaptive prompt fusion},
  author={Liang, Quanmin and Li, Qiang and Liu, Shuai and Cao, Xinzi and Lu, Jinyi and Yang, Feidiao and Zhang, Wei and Huang, Kai and Tian, Yonghong},
  booktitle={2025 IEEE/CVF International Conference on Computer Vision (ICCV)},
  pages={8656--8667},
  year={2025},
  organization={IEEE}
}

@inproceedings{hao2026eva,
  title={Maximizing asynchronicity in event-based neural networks},
  author={Hao, Haiqing and Zubic, Nikola and He, Weihua and Sui, Zhipeng and Scaramuzza, Davide and Wang, Wenhui},
  booktitle={International Conference on Learning Representations},
  volume={2026},
  pages={123834--123855},
  year={2026}
}

@inproceedings{wang2024dust3r,
  title={Dust3r: Geometric 3d vision made easy},
  author={Wang, Shuzhe and Leroy, Vincent and Cabon, Yohann and Chidlovskii, Boris and Revaud, Jerome},
  booktitle={2024 IEEE/CVF Conference on Computer Vision and Pattern Recognition (CVPR)},
  pages={20697--20709},
  year={2024},
  organization={IEEE}
}

@article{lee2026mogaf,
  title={Space-Time Forecasting of Dynamic Scenes with Motion-aware Gaussian Grouping},
  author={Lee, Junmyeong and Choi, Hoseung and Cho, Minsu},
  journal={arXiv preprint arXiv:2602.21668},
  year={2026}
}

@inproceedings{bartolomei2026eventhub,
  title={EventHub: Data Factory for Generalizable Event-Based Stereo Networks without Active Sensors},
  author={Bartolomei, Luca and Tosi, Fabio and Poggi, Matteo and Mattoccia, Stefano and Gallego, Guillermo},
  booktitle={Proceedings of the IEEE/CVF Conference on Computer Vision and Pattern Recognition},
  pages={37063--37074},
  year={2026}
}

@inproceedings{han2026event3dmotion,
  title={Unsupervised 3d Motion Estimation Using Event Camera},
  author={Han, Han and Zhai, Wei and Zhao, Tiesong and Li, Bin and Cao, Yang and Zha, Zheng-jun},
  booktitle={Proceedings of the IEEE/CVF Conference on Computer Vision and Pattern Recognition},
  pages={8067--8076},
  year={2026}
}

@inproceedings{hagenaars2025ondevice,
  title={On-device self-supervised learning of low-latency monocular depth from only events},
  author={Hagenaars, Jesse J and Wu, Yilun and Paredes-Vall{\'e}s, Federico and Stroobants, Stein and de Croon, Guido CHE},
  booktitle={2025 IEEE/CVF Conference on Computer Vision and Pattern Recognition (CVPR)},
  pages={17114--17123},
  year={2025},
  organization={IEEE}
}

@inproceedings{zhao2025fulldof,
  title={Full-dof egomotion estimation for event cameras using geometric solvers},
  author={Zhao, Ji and Guan, Banglei and Liu, Zibin and Kneip, Laurent},
  booktitle={2025 IEEE/CVF Conference on Computer Vision and Pattern Recognition (CVPR)},
  pages={11515--11524},
  year={2025},
  organization={IEEE}
}

@inproceedings{hamann2025etap,
  title={Etap: Event-based tracking of any point},
  author={Hamann, Friedhelm and Gehrig, Daniel and Febryanto, Filbert and Daniilidis, Kostas and Gallego, Guillermo},
  booktitle={2025 IEEE/CVF Conference on Computer Vision and Pattern Recognition (CVPR)},
  pages={27186--27196},
  year={2025},
  organization={IEEE}
}

@article{noori2026geowm,
  title={GeoWM: Efficient Direct World Modeling in Explicit Geometry},
  author={Noori, Mehrdad and Wu, Guile and Hosseini, Sam and Bai, Dongfeng},
  journal={arXiv preprint arXiv:2610.07381},
  year={2026}
}

@article{sen2026etide,
  title={E-TIDE: Fast, Structure-Preserving Motion Forecasting from Event Sequences},
  author={Sen, Biswadeep and Cottereau, Benoit R and Cuperlier, Nicolas and Sim, Terence},
  journal={arXiv preprint arXiv:2603.27757},
  year={2026}
}

@article{gehrig2021ramnet,
  title={Combining events and frames using recurrent asynchronous multimodal networks for monocular depth prediction},
  author={Gehrig, Daniel and R{\"u}egg, Michelle and Gehrig, Mathias and Hidalgo-Carri{\'o}, Javier and Scaramuzza, Davide},
  journal={IEEE Robotics and Automation Letters},
  volume={6},
  number={2},
  pages={2822--2829},
  year={2021},
  publisher={IEEE}
}

@inproceedings{cui2026peod,
  title={Peod: A pixel-aligned event-rgb benchmark for object detection under challenging conditions},
  author={Cui, Luoping and Liu, Hanqing and Liu, Mingjie and Lin, Endian and Jiang, Donghong and Wang, Yuhao and Zhu, Chuang},
  booktitle={Proceedings of the AAAI Conference on Artificial Intelligence},
  volume={40},
  number={22},
  pages={18207--18215},
  year={2026}
}

@inproceedings{chaney2023m3ed,
  title={M3ed: Multi-robot, multi-sensor, multi-environment event dataset},
  author={Chaney, Kenneth and Cladera, Fernando and Wang, Ziyun and Bisulco, Anthony and Hsieh, M Ani and Korpela, Christopher and Kumar, Vijay and Taylor, Camillo J and Daniilidis, Kostas},
  booktitle={2023 IEEE/CVF conference on computer vision and pattern recognition workshops (CVPRW)},
  pages={4016--4023},
  year={2023},
  organization={IEEE}
}

@inproceedings{boduljak2026vfmf,
  title={VFMF: Dense Forecasting by Generating Foundation Model Features},
  author={Boduljak, Gabrijel and Lan, Yushi and Rupprecht, Christian and Vedaldi, Andrea},
  booktitle={Forty-third International Conference on Machine Learning},
  year={2026}
}

@inproceedings{xia2026drivelaw,
  title={Drivelaw: Unifying planning and video generation in a latent driving world},
  author={Xia, Tianze and Li, Yongkang and Zhou, Lijun and Yao, Jingfeng and Xiong, Kaixin and Sun, Haiyang and Wang, Bing and Ma, Kun and Chen, Guang and Ye, Hangjun and others},
  booktitle={Proceedings of the IEEE/CVF Conference on Computer Vision and Pattern Recognition},
  pages={39701--39712},
  year={2026}
}

@article{zhu2018evflownet,
  title={EV-FlowNet: Self-supervised optical flow estimation for event-based cameras},
  author={Zhu, Alex Zihao and Yuan, Liangzhe and Chaney, Kenneth and Daniilidis, Kostas},
  journal={arXiv preprint arXiv:1802.06898},
  year={2018}
}

@inproceedings{gehrig2021eraft,
  title={E-raft: Dense optical flow from event cameras},
  author={Gehrig, Mathias and Millh{\"a}usler, Mario and Gehrig, Daniel and Scaramuzza, Davide},
  booktitle={2021 International Conference on 3D Vision (3DV)},
  pages={197--206},
  year={2021},
  organization={IEEE}
}

@inproceedings{yang2024vidar,
  title={Visual point cloud forecasting enables scalable autonomous driving},
  author={Yang, Zetong and Chen, Li and Sun, Yanan and Li, Hongyang},
  booktitle={2024 IEEE/CVF Conference on Computer Vision and Pattern Recognition (CVPR)},
  pages={14673--14684},
  year={2024},
  organization={IEEE}
}

@inproceedings{liu2026depth,
  title={Depth Hypothesis Guided Iterative Refinement for Event-Image Monocular Depth Estimation},
  author={Liu, Daikun and Wang, Teng and Sun, Changyin},
  booktitle={Proceedings of the IEEE/CVF Conference on Computer Vision and Pattern Recognition},
  pages={29504--29513},
  year={2026}
}

@inproceedings{zhang2025hafunet,
  title={HAFUNet: a hierarchical attention fusion network for monocular depth estimation integrating event and frame data},
  author={Zhang, Siyuan and Wang, Xiaoping and Li, Jiang and Feng, Weibin and Zhan, Xin and Huang, Hongzhi},
  booktitle={Proceedings of the 33rd ACM International Conference on Multimedia},
  pages={1395--1403},
  year={2025}
}

@inproceedings{liu2025edcflow,
  title={EDCFlow: Exploring temporally dense difference maps for event-based optical flow estimation},
  author={Liu, Daikun and Cheng, Lei and Wang, Teng and Sun, Changyin},
  booktitle={2025 IEEE/CVF Conference on Computer Vision and Pattern Recognition (CVPR)},
  pages={1984--1993},
  year={2025},
  organization={IEEE}
}

@article{liu2025seeing,
  title={Seeing Beyond Local Events: Recurrent Optical Flow Estimation With Hierarchical Motion Aggregation},
  author={Liu, Daikun and Wang, Teng and Sun, Changyin},
  journal={IEEE Robotics and Automation Letters},
  year={2025},
  publisher={IEEE}
}

@article{kai2026evtexturepp,
  title={{EvTexture++}: Event-Driven Texture Enhancement for Video Super-Resolution},
  author={Kai, Dachun and Lu, Jiayao and Zhang, Yueyi and Sun, Xiaoyan},
  journal={IEEE Transactions on Pattern Analysis and Machine Intelligence},
  volume={48},
  number={6},
  pages={6642--6659},
  year={2026},
  publisher={IEEE}
}

@inproceedings{wang2026evreflection,
  title={{EvReflection}: Event-Driven Micro-Dynamics for Reflection Removal},
  author={Wang, Jiaxiao and Kai, Dachun and Zhu, Huyue and Hu, Quanquan and Xu, Zhenyang and Sun, Xiaoyan},
  booktitle={Forty-third International Conference on Machine Learning},
  year={2026}
}

@inproceedings{kai2026seeing,
  title={Seeing the Unseen: Zooming in the Dark with Event Cameras},
  author={Kai, Dachun and Xiao, Zeyu and Zhu, Huyue and Wang, Jiaxiao and Zhang, Yueyi and Sun, Xiaoyan},
  booktitle={Proceedings of the AAAI Conference on Artificial Intelligence},
  volume={40},
  number={7},
  pages={5593--5601},
  year={2026}
}

@inproceedings{kai2025evdeblurvsr,
  title={Event-Enhanced Blurry Video Super-Resolution},
  author={Kai, Dachun and Zhang, Yueyi and Wang, Jin and Xiao, Zeyu and Xiong, Zhiwei and Sun, Xiaoyan},
  booktitle={Proceedings of the AAAI Conference on Artificial Intelligence},
  volume={39},
  number={4},
  pages={4175--4183},
  year={2025}
}

@article{yin2026holoworld,
  title={{Holo-World}: Unified Camera, Object and Weather Control for Video World Model},
  author={Yin, Xiangchen and Sun, Wenzhang and Yuan, Jiahui and Liu, Zijie and Chen, Yinda and Li, Wei and Kai, Dachun and Wang, Chunfeng and Sun, Xiaoyan},
  journal={arXiv preprint arXiv:2606.20083},
  year={2026}
}
